\PassOptionsToPackage{table}{xcolor}
\documentclass{fairmeta}

\makeatletter
\providecommand{\@LN}[2]{}
\providecommand{\@LN@col}[1]{}
\makeatother

\usepackage{amsmath,amssymb}
\usepackage{graphicx}
\usepackage{tabularx}
\usepackage{array}
\usepackage{booktabs}
\usepackage{placeins}
\usepackage{url}
\hypersetup{colorlinks=true,citecolor=tsinghuapurple,linkcolor=black,urlcolor=black,filecolor=black,pdftitle={4DCodeArena: Benchmarking Coding Agents for Executable 4D World Modeling},pdfauthor={Zheng Jiang, Dongyu Chen, Rui Zhu, Yiming Chen, Houde Qian, Chaoyang Li, He Wang, Ling Li, Bo Peng, Yuxuan Liu, Lifeng Sun},pdfsubject={Benchmarking executable world construction and transition from visual evidence}}

\newcommand{\emptycell}{\textemdash}
\newcommand{\bench}{4DCodeArena}
\newcommand{\modellogo}[1]{\raisebox{-0.22em}{\includegraphics[height=1.02em]{assets/logos/#1.png}}\hspace{0.34em}}

\definecolor{heatblue}{HTML}{4A86C5}
\definecolor{oursrow}{HTML}{EFF5FC}
\definecolor{harveyink}{HTML}{476384}
\definecolor{harveyrim}{HTML}{8DA2BA}
\definecolor{pilltxtbg}{HTML}{EEF2F7}
\definecolor{pilltxtfg}{HTML}{334155}
\definecolor{pillimgbg}{HTML}{E6F2F0}
\definecolor{pillimgfg}{HTML}{1F635C}
\definecolor{pillvidbg}{HTML}{EFEBF9}
\definecolor{pillvidfg}{HTML}{553C9A}

\newcommand{\cfull}{\tikz[baseline=-0.58ex]\filldraw[fill=harveyink,draw=harveyink,line width=0.45pt] (0,0) circle (0.58ex);}
\newcommand{\cempty}{\tikz[baseline=-0.58ex]\draw[draw=harveyrim,line width=0.55pt,fill=white] (0,0) circle (0.58ex);}
\newcommand{\chalf}{\tikz[baseline=-0.58ex]{%
  \draw[draw=harveyink,line width=0.5pt,fill=white] (0,0) circle (0.58ex);%
  \fill[harveyink] (0,0.58ex) arc (90:270:0.58ex) -- cycle;%
}}
\newcommand{\modpill}[3]{%
  \tikz[baseline=(t.base)]\node[fill=#1,text=#2,rounded corners=1.8pt,inner xsep=3.4pt,inner ysep=1.3pt,font=\sffamily\scriptsize\bfseries] (t) {#3};%
}
\newcommand{\ptext}{\modpill{pilltxtbg}{pilltxtfg}{Text}}
\newcommand{\pimg}{\modpill{pillimgbg}{pillimgfg}{Image}}
\newcommand{\pvid}{\modpill{pillvidbg}{pillvidfg}{Video}}

\title{4DCodeArena: Benchmarking Coding Agents for Executable 4D World Modeling}
\author{\mbox{Zheng Jiang}}
\author{\mbox{Dongyu Chen}}
\author{\mbox{Rui Zhu}}
\author{\mbox{Yiming Chen}}
\author{\mbox{Houde Qian}}
\author{\mbox{Chaoyang Li}}
\author{\mbox{He Wang}}
\author{\mbox{Ling Li}}
\author{\mbox{Bo Peng}}
\author{\mbox{Yuxuan Liu}}
\author[\dagger]{\mbox{Lifeng Sun}}
\affiliation{Tsinghua University}
\contribution[\dagger]{Corresponding author}
\metadata[Dataset]{\url{https://huggingface.co/datasets/jz24/4DCodeArena}}
\metadata[Contact]{\href{mailto:jz24@mails.tsinghua.edu.cn}{jz24@mails.tsinghua.edu.cn}\quad\href{mailto:sunlf@tsinghua.edu.cn}{sunlf@tsinghua.edu.cn}}
\date{\today}
\abstract{Coding agents can now write executable programs that synthesize three-dimensional scenes and animations. Visually grounded 4D world modeling, however, demands more than matching a single view or scripting a detached motion: an agent must reconstruct an observed 3D scene and then evolve that same world toward a new goal. A scene that looks right from the opening camera can fall apart once motion begins, and an animation that reaches its target can still contradict the observed structure or its own history. Existing benchmarks largely test static procedural modeling, replay of motion already present in the input, or text-only simulation without visual grounding. We introduce \bench{}, a benchmark of 158 tasks (79 image-conditioned and 79 video-prefix tasks) spanning seven scene domains and six task families. Given a visual reference and a goal-focused English specification, an agent works in an isolated container for up to four hours to build an editable Blender scene and render its evolution. Video tasks additionally require reconstructing the full observed prefix in 3D and continuing across the observation boundary while preserving identities, motion phases, and prior state changes. A sealed verifier scores each submission on 4,233 graded atomic checks that separate World Construction from World Transition, combining deterministic Blender program checks with a fixed multi-view visual judge. Evaluating frontier model--harness systems reveals a wide capability gap between the strongest and weakest agents. Weaker systems often produce animations that run but rest on collapsed 3D layouts, while contact-rich physical causality remains the hardest dimension for every system. Even the strongest agents rarely deliver fully defect-free worlds, leaving substantial headroom for future work.}

\begin{document}
\maketitle
\pagestyle{plain}
\thispagestyle{empty}

\section{Introduction}

Coding agents are increasingly used to build three-dimensional scenes and dynamic simulations as executable programs \citep{gao2026threedcodebench,shen2026fourdcodebench,zhang2026codeworlds,fang2026blenderworld}, building on general-purpose agents that reason and act through code \citep{yao2023react,yang2024sweagent,jiang2026frontieropd}. Because code represents geometry, part attachments, and temporal behavior explicitly, it offers an inspectable medium for 4D world modeling that complements learned video world models \citep{bruce2024genie}. Moving from passive reconstruction to goal-directed world evolution, however, tightly couples spatial grounding with temporal reasoning \citep{yang2025thinking,jiang2026ttsp}. A single image or video clip leaves unseen surfaces and physical parameters underdetermined, yet later interactions constrain how these ambiguities may be resolved: inferred geometry must sustain the required contacts, mechanical joints must hold together under motion, and early state changes must persist when later events depend on them. On video inputs, the frames before the observation boundary also fix object identities, motion phases, and ongoing causal processes that any valid continuation must respect. A constructed scene can therefore match the opening view yet break as soon as objects interact, and a scripted animation can reach the requested endpoint in ways that violate the observed world.

Existing benchmarks evaluate isolated slices of this problem (Table~\ref{tab:benchmarks}). Procedural 3D benchmarks measure static geometry without temporal evolution \citep{gao2026threedcodebench}. Inverse-graphics video benchmarks ask agents to replay motion that is already present in the input clip \citep{shen2026fourdcodebench,liang2026visphyworld,tang2026bvb,kovacic2026mpmworlds}, rather than executing a new intervention beyond the observation window. Text-conditioned 4D benchmarks synthesize dynamic scenes without visual grounding \citep{liu2026simworlds,zhang2026codeworlds,xie2026physcodebench}. Reference-conditioned scene benchmarks either rely on hidden synthetic 3D geometry and trajectories \citep{zhao2026sceneactbench} or score source-length video reconstruction with aggregate binary rubrics that do not separate static structure from dynamic evolution \citep{fang2026blenderworld}. Whether a coding agent can reconstruct an observed world and then carry out a history-constrained, goal-directed transition inside that same executable scene therefore remains untested.

\begin{figure}[t]
\centering
\includegraphics[width=\textwidth]{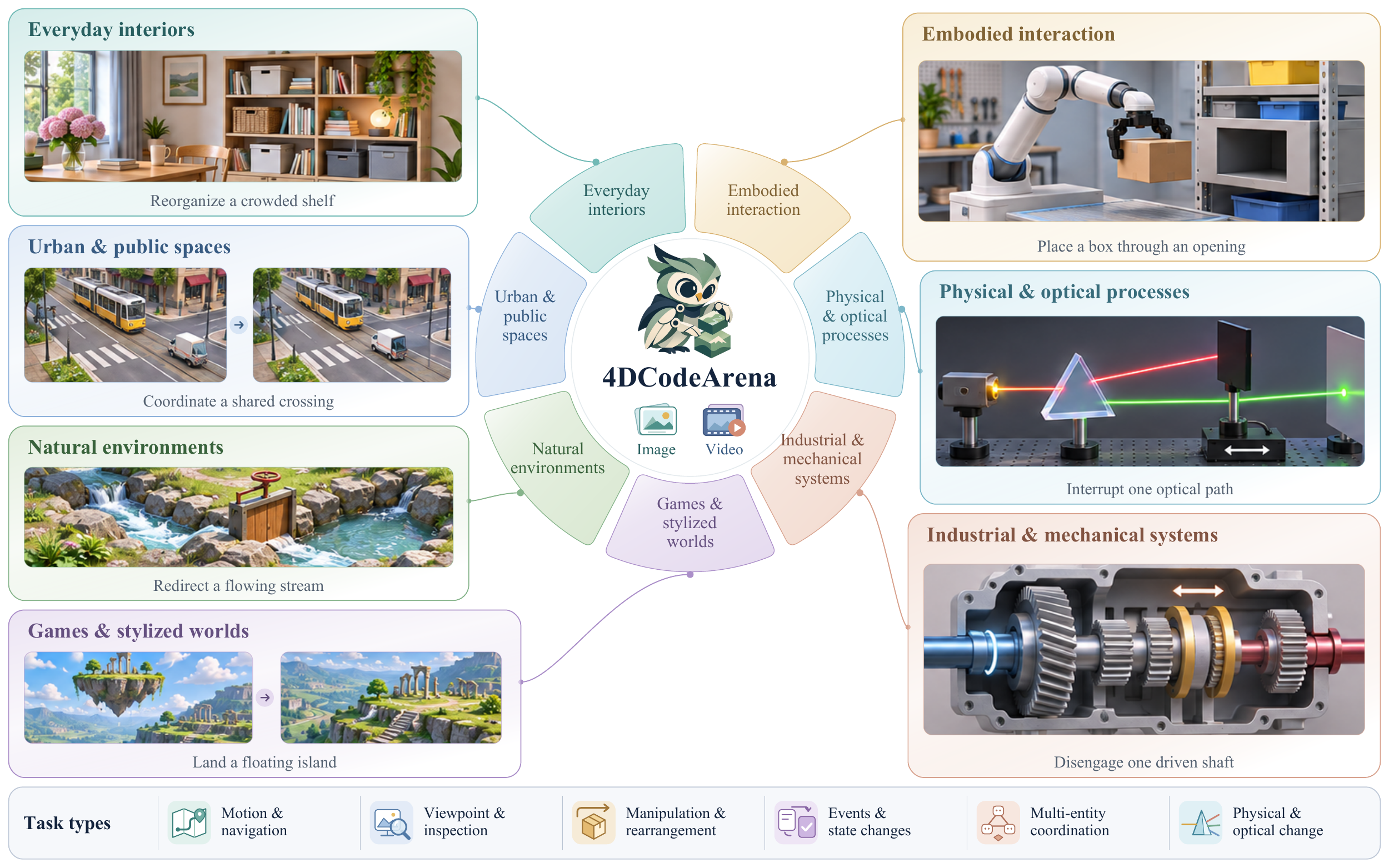}
\caption{Overview of \bench{}. Seven scene domains surround the central emblem with illustrative task goals in the outer panels, while six task families form a shared axis across domains. Each task pairs a still image or continuous video prefix with a goal-focused English specification for 3D construction and 4D evolution. Scene illustrations are conceptual examples; equal-sized sectors denote categories rather than frequencies.}
\label{fig:overview}
\end{figure}

To close this gap, we introduce \bench{}, a benchmark of 158 executable 4D world-modeling tasks spanning seven scene domains and six task families, split evenly between 79 still images and 79 continuous video prefixes (Figure~\ref{fig:overview}). Each task pairs a visual reference with a goal-focused English specification that states the target outcome and essential invariants, without prescribing an implementation plan or treating unseen back surfaces as hidden ground truth. Inside a network-isolated container, the agent writes and runs headless Blender scripts, renders diagnostic views to actively inspect its own work \citep{jiang2026vista}, and submits an editable 3D scene together with the rendered sequence. On image tasks, it reconstructs the observed scene and executes the requested transition; on video tasks, it reconstructs the entire observed prefix in 3D and continues seamlessly past the observation boundary.

To separate structural shortcuts from dynamic failures without restricting modeling technique, a sealed verifier scores each submission along two complementary dimensions: \emph{World Construction}, covering entity form, spatial layout, and physical support, and \emph{World Transition}, covering goal completion, motion quality, physical causality, and dependent state continuity. Instead of a single holistic rating, \bench{} decomposes evaluation into 4,233 graded, evidence-grounded atomic checks, combining programmatic inspection of the Blender scene with a fixed visual judge that examines off-axis 3D renders and frame strips around the observation boundary. Keyframes, rigs, constraints, and physical solvers are equally admissible as long as they satisfy the observable public contract.

Our contributions are threefold:
\begin{itemize}
    \item \textbf{Benchmark construction.} We construct \bench{}, an expert-verified benchmark that requires agents to reconstruct an observed scene from an image or video prefix and evolve that same editable world toward a stated goal, balanced across image and video inputs, scene domains, and task families.
    \item \textbf{Evaluation protocol.} We propose a sealed hybrid verification protocol that decomposes each task into graded atomic checks, separates World Construction from World Transition, and combines deterministic scene inspection with off-axis multi-view visual judging, while keeping all valid modeling strategies admissible.
    \item \textbf{Empirical analysis.} We conduct a systematic study of frontier model--harness systems, revealing a crossover between Construction and Transition errors across capability tiers, a sharp 3D spatial-layout cliff in weaker agents, a shared bottleneck in contact-rich physical causality, and a large remaining gap to defect-free execution.
\end{itemize}

\section{Related Work}

\begin{table}[t]
\centering
\caption{Comparison of \bench{} with programmatic 3D and 4D benchmarks. \emph{Visual grounding} denotes conditioning on input imagery or video; \emph{Goal continuation} denotes executing a new goal-directed transition beyond static reconstruction or observed clip replay; \emph{GT-free 3D} indicates that evaluation does not require hidden synthetic 3D meshes or trajectories; \emph{C/T decoupled} denotes separate graded scoring of spatial construction and temporal transition; and \emph{Hybrid verifier} combines executable scene inspection with visual judging.}
\label{tab:benchmarks}
\small
\begingroup
\setlength{\tabcolsep}{5.2pt}
\renewcommand{\arraystretch}{1.24}
\resizebox{\textwidth}{!}{%
\begin{tabular}{llcccccc}
\toprule
\textbf{Benchmark} & \textbf{Inputs} & \textbf{3D Scene} & \textbf{Visual Grounding} & \textbf{Goal Continuation} & \textbf{GT-Free 3D} & \textbf{C/T Decoupled} & \textbf{Hybrid Verifier} \\
\midrule
3DCodeBench & \ptext~\pimg & \cfull & \chalf & \cempty & \chalf & \cempty & \chalf \\
PhysCodeBench & \ptext & \cfull & \cempty & \cfull & \cfull & \cempty & \chalf \\
Code2Worlds & \ptext & \cfull & \cempty & \cfull & \cfull & \cempty & \cempty \\
SimWorlds & \ptext & \cfull & \cempty & \cfull & \cfull & \cempty & \cempty \\
FrontierVideo & \ptext~\pimg & \chalf & \chalf & \cfull & \cfull & \cempty & \cfull \\
MPMWorlds / $\Delta$ynamics & \pvid & \chalf & \cfull & \chalf & \cempty & \cempty & \chalf \\
VisPhyWorld / BVB & \pvid & \cfull & \cfull & \cempty & \cfull & \cempty & \cempty \\
4DCodeBench & \pvid & \cfull & \cfull & \cempty & \chalf & \cempty & \cfull \\
SceneActBench & \pimg & \cfull & \cfull & \cfull & \cempty & \cempty & \chalf \\
BlenderWorld & \ptext~\pimg~\pvid & \cfull & \chalf & \chalf & \cfull & \cempty & \cempty \\
\midrule
\rowcolor{oursrow}\textbf{\bench{} (ours)} & \pimg~\pvid & \cfull & \cfull & \cfull & \cfull & \cfull & \cfull \\
\bottomrule
\multicolumn{8}{l}{\footnotesize \cfull~supported on all tasks \quad \chalf~partial or subset of tasks \quad \cempty~not supported} \\
\end{tabular}%
}
\endgroup
\end{table}

\paragraph{Programmatic scene generation.}
Early systems used language models to write programs that construct and edit Blender scenes \citep{sun20233dgpt,hu2024scenecraft}. The resulting code exposes object geometry and spatial relations, although evaluation often relied on static renders or user studies. More recent benchmarks vary in what the program must produce (Table~\ref{tab:benchmarks}). 3DCodeBench evaluates procedural modeling of static 3D assets \citep{gao2026threedcodebench}. PhysCodeBench, Code2Worlds, and SimWorlds extend generation to dynamic simulations specified in text \citep{xie2026physcodebench,zhang2026codeworlds,liu2026simworlds}. FrontierVideo checks editable video projects against object specifications and questions about screenplay events \citep{frontiervideo2026}. When a scene is supplied visually, the agent also has to infer which parts support one another and how those attachments constrain subsequent motion.

\paragraph{Reconstruction and continuation from video.}
In analysis by synthesis, a candidate scene is evaluated through the observations it would generate \citep{kulkarni2015picture}. Video reconstruction benchmarks use different forms of evidence for this comparison. 4DCodeBench compares rendered views and time-varying meshes \citep{shen2026fourdcodebench}, VisPhyWorld measures agreement in keyframes and optical flow \citep{liang2026visphyworld}, and BVB asks agents to recreate indoor video clips in Blender \citep{tang2026bvb}. MPMWorlds and $\Delta$ynamics go beyond the observed interval by estimating physical parameters from a video prefix and extrapolating motion \citep{kovacic2026mpmworlds,kao2026dynamics}. Goal-directed continuation adds a constraint at the observation boundary. The agent must carry forward the state inferred from the prefix while accounting for the effects of a newly requested intervention.

\paragraph{Evaluating executable worlds.}
Visual reasoning benchmarks test predictions about physical events and spatial relations \citep{yi2020clevrer,bear2021physion,yang2025thinking}, while VBench assesses generated videos \citep{huang2024vbench}. An executable scene also permits direct inspection of geometry and motion. SceneActBench checks goal-directed changes against synthetic 3D geometry and trajectories \citep{zhao2026sceneactbench}. BlenderWorld uses multi-view renders and binary rubrics to evaluate Blender projects, with video tasks focused on reproducing the supplied clip \citep{fang2026blenderworld}. Following agent benchmarks that evaluate artifacts in isolated environments \citep{jimenez2024swebench,jiang2026workflowarena}, \bench{} combines Blender inspection with rubric-based model judging \citep{zheng2023judging}. Separate scores for construction and transition distinguish an error in the initial scene, such as a missing vessel opening, from a failure of the subsequent interaction, such as liquid passing through an intact wall.

\section{\bench{} Benchmark Design}

\bench{} is designed around four requirements. First, spatial construction and temporal transition must be coupled, so that flat 2D shortcuts break under motion and animations that ignore the observed structure fail verification. Second, evaluation must be bound to observable visual evidence and public invariants, without penalizing plausible completions of unseen geometry. Third, specifications must state target outcomes rather than step-by-step plans, so that diverse modeling techniques remain admissible. Fourth, tasks must span balanced image and video modalities across diverse physical domains. Section~\ref{sec:formulation} defines the task rollout and deliverables, Section~\ref{sec:authoring} describes benchmark construction, Section~\ref{sec:protocol} details the sealed grading protocol, and Section~\ref{sec:statistics} summarizes the task bank.

\subsection{Task Formulation and Rollout Loop}
\label{sec:formulation}

Each task $i$ provides a public input $x = (v, g, \mathcal{I})$, where $v$ is either a still image $I$ or a continuous video prefix $V_{[0,\tau]}$ of duration $\tau$, $g$ is a goal-focused English brief, and $\mathcal{I} = \{c_1, \dots, c_k\}$ is a set of task invariants. Running inside a network-isolated Harbor container with a 4-hour wall-clock budget, the agent iteratively writes Python scripts, executes headless Blender, renders diagnostic views or frame strips to inspect its own geometry and motion, and submits a bundle
\begin{equation}
y = (B, P, R, M, D),
\end{equation}
consisting of a self-contained Blender scene $B$ (\texttt{scene.blend}), the generating code and local assets $P$ (\texttt{generate.py}), a rendered video $R$ (\texttt{preview.mp4}), an object-to-role map $M$ (\texttt{object\_map.json}), and a concise summary $D$ (\texttt{README.md}). All meshes, materials, rigs, lighting, and animations needed to reproduce $R$ must reside directly in $B$.

\paragraph{Image-conditioned and video-conditioned regimes.}
On image tasks ($v = I$), the agent reconstructs the task-relevant 3D scene from the input view and animates it to achieve $g$ subject to $\mathcal{I}$. Unseen surfaces must be completed coherently enough to support requested contacts and camera motion, but exact hidden geometry is never treated as ground truth. On video tasks ($v = V_{[0,\tau]}$), the agent reconstructs the full observed prefix $[0, \tau]$ as an animated 3D scene and continues that same world over $(\tau, T]$ to realize $g$. The output video $R$ covers both $[0, \tau]$ and $(\tau, T]$ with $\tau$ stated publicly. Copying input frames or projecting video onto flat planes scores zero; continuation across $t = \tau$ must preserve object identities, spatial relations, velocities, and prior state changes established during $[0, \tau]$.

\paragraph{Illustrative example and solution equivalence.}
In the cutaway-glass pouring task (\emph{From Cutaway Glass to Floor Puddle}, $\tau = 5.0$\,s), for example, the agent sees liquid pour into an open cutaway vessel with a red cross-section plane until shutoff at $t = 5.0$\,s. It must reconstruct the open 3D cavity and prefix pour over $[0, 5.0]$\,s, then tip the glass in $(5.0, T]$ without resetting the sloshing pool so liquid overflows the lowered lip, runs down the outer wall into a conserved floor puddle, and settles upright. Keyframes, armatures, constraints, procedural scripts, and fluid or rigid-body solvers are equally admissible so long as required 3D geometry is modeled in $B$ and no unpermitted entities or forces appear.

\subsection{Benchmark Construction}
\label{sec:authoring}

\begin{figure}[t]
\centering
\includegraphics[width=\textwidth]{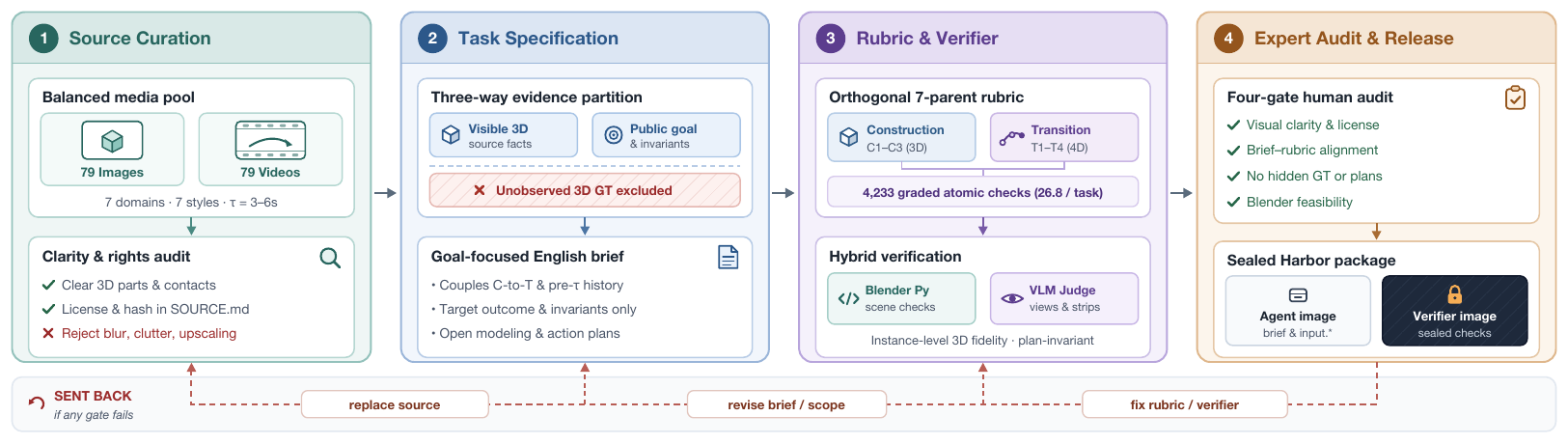}
\caption{Four-stage task construction and audit pipeline. (1) Source curation screens diverse visual media for legibility, 3D structural affordances, and documented rights. (2) Task specification partitions visible 3D facts, stipulated goals, and excluded unobserved geometry into a plan-free English brief. (3) Rubric design compiles 4,233 decoupled C/T checks paired with programmatic Blender and multi-view VLM verification. (4) Four-gate human audit checks alignment and feasibility before sealing separate agent and grading images; dashed arrows mark revision loops.}
\label{fig:pipeline}
\end{figure}

Building verifiable 4D tasks from visual media without underlying 3D ground truth requires tight control over source clarity, evidence boundaries, rubric orthogonality, and shortcut resistance. Each task passes the four-stage pipeline in Figure~\ref{fig:pipeline}; failing any gate sends the task back for revision or exclusion.

\paragraph{Source curation.}
Raw web videos and images often contain motion blur, heavy compression, tiny subjects, or cluttered framing that conflate perceptual noise with 3D modeling difficulty. Purely decorative scenes likewise lack structural interfaces that can sustain a causal transition. We curate sources across stylized 3D renders, real captures, animations, simulations, simultaneous-scene diagrams, paintings, and pixel art by screening both visual legibility and 3D structural affordances. Retained sources show clear part geometry, contact boundaries, articulations, and motion phases at native display scale without generative upscaling, and every item carries a verified license and hash record (\texttt{SOURCE.md}).

\paragraph{Task specification and evidence partitioning.}
Without 3D ground truth, task prompts risk two opposite failure modes. Weakly coupled goals let an agent reach the endpoint with flat 2D cutouts or continue a video from its final frame alone, whereas over-prescribed briefs either test invisible back surfaces or dictate step-by-step choreography. To avoid both, every task anchors its transition directly to visible 3D constraints—such as clearance-bounded transport, multi-body contact handoffs, deformable sheet guidance, or pre-$\tau$ momentum and fill history—and explicitly partitions three evidence classes: (i) source-visible 3D structure and prefix events, (ii) publicly stipulated post-observation goals and invariants, and (iii) excluded unobserved properties that never enter scoring. Automated and human reviews strip implementation advice and evaluator terminology so intermediate paths and modeling methods stay open.

\paragraph{Decoupled rubric and verifier design.}
Holistic VLM ratings tend to reward superficial 2D resemblance, while naive checklists can penalize a single geometric omission twice, once under Construction and again under Transition, or punish valid alternative trajectories. We therefore decompose each task into graded atomic checks across seven parents (26.8 checks per task on average). Full credit requires instance-level 3D fidelity rather than generic primitive placeholders, and off-axis renders of \texttt{scene.blend} expose single-view camera illusions. Checks separate initial structural defects (World Construction) from temporal, causal, or $\tau$-boundary defects (World Transition), accept equally valid trajectories, and pair geometric or kinematic predicates that monocular views cannot resolve with deterministic Blender Python verifiers.

\paragraph{Four-gate expert audit and Harbor sealing.}
Human reviewers audit every candidate package against four blocking gates: (1) visual legibility and verified redistribution rights; (2) public or visible-source support for every atomic check; (3) absence of plan over-prescription or rubric leakage in \texttt{instruction.md}; and (4) Blender feasibility and verifier soundness. In several early drafts, for instance, auditors caught checks that penalized unseen back-wall thickness or prescribed which robot hand had to grasp an object first; these tasks were returned to generalize their briefs and anchors before admission. Admitted tasks are sealed into separate agent and grading container images with SHA-256 manifests, so the agent container mounts only \texttt{instruction.md} and \texttt{/app/input.*} while all rubrics and verifiers remain in the grading image.

\subsection{Sealed Hybrid Evaluation Protocol}
\label{sec:protocol}

\paragraph{Scoring parents and graded credits.}
Every task populates all seven scoring parents across two dimensions:
\begin{itemize}
    \item \textbf{World Construction} evaluates static and structural fidelity across \emph{Entity form and appearance} (C1), \emph{Spatial configuration} (C2), and \emph{Structural integrity and support} (C3), testing part geometry, relative proportions, 3D coordinates, depth layering, contacts, and physical support.
    \item \textbf{World Transition} evaluates dynamic execution across \emph{Task completion and consistency} (T1), \emph{Motion and behavior} (T2), \emph{Physical interaction and causality} (T3), and \emph{Dependent dynamics and state change} (T4), testing goal outcomes, kinematic smoothness, non-penetrating force transmission, state persistence, and continuity across $t = \tau$.
\end{itemize}
Each atomic check $j$ carries a frozen importance weight $w_j \in \{3, 2, 1\}$ (core, standard, auxiliary) and receives a graded credit $r_j \in \{1.0, 0.5, 0.25, 0.0\}$ corresponding to \emph{met}, \emph{minor defect}, \emph{major defect}, or \emph{not met} (see Appendix~\ref{app:rubric} for the full seven-parent specification and tier distribution).

\paragraph{Aggregation.}
For task $i$ and parent $p$, the parent score $S_{i,p} \in [0, 100]$ is the weight-normalized check average:
\begin{equation}
S_{i,p} = 100 \cdot \frac{\sum_{j \in \mathcal{C}_{i,p}} w_{j} \, r_{j}}{\sum_{j \in \mathcal{C}_{i,p}} w_{j}}.
\end{equation}
Dimension scores combine parent scores as
\begin{equation}
\label{eq:dim_scores}
C_i = \frac{1}{3}\bigl(S_{i,\mathrm{C1}} + S_{i,\mathrm{C2}} + S_{i,\mathrm{C3}}\bigr), \qquad
T_i = 0.1\,S_{i,\mathrm{T1}} + 0.3\,S_{i,\mathrm{T2}} + 0.3\,S_{i,\mathrm{T3}} + 0.3\,S_{i,\mathrm{T4}},
\end{equation}
and the overall task score is $(C_i + T_i) / 2$. T1 receives a smaller share of $T_i$ by design: reaching a requested endpoint is the obligation most easily satisfied by scripted keyframes, and its preconditions are already exercised by the motion, causality, and state-continuity checks in T2--T4. This weighting keeps $T_i$ focused on \emph{how} a goal is reached, so endpoint-only animations cannot dominate the Transition score. System scores are macro-averages over all 158 tasks, reported alongside separate $C$, $T$, and parent scores so strong static modeling cannot mask broken dynamics. If a submission omits a prerequisite event so all conditional downstream checks under a dependent transition parent go untriggered, that parent receives zero credit.

\begin{figure}[t]
\centering
\includegraphics[width=\textwidth]{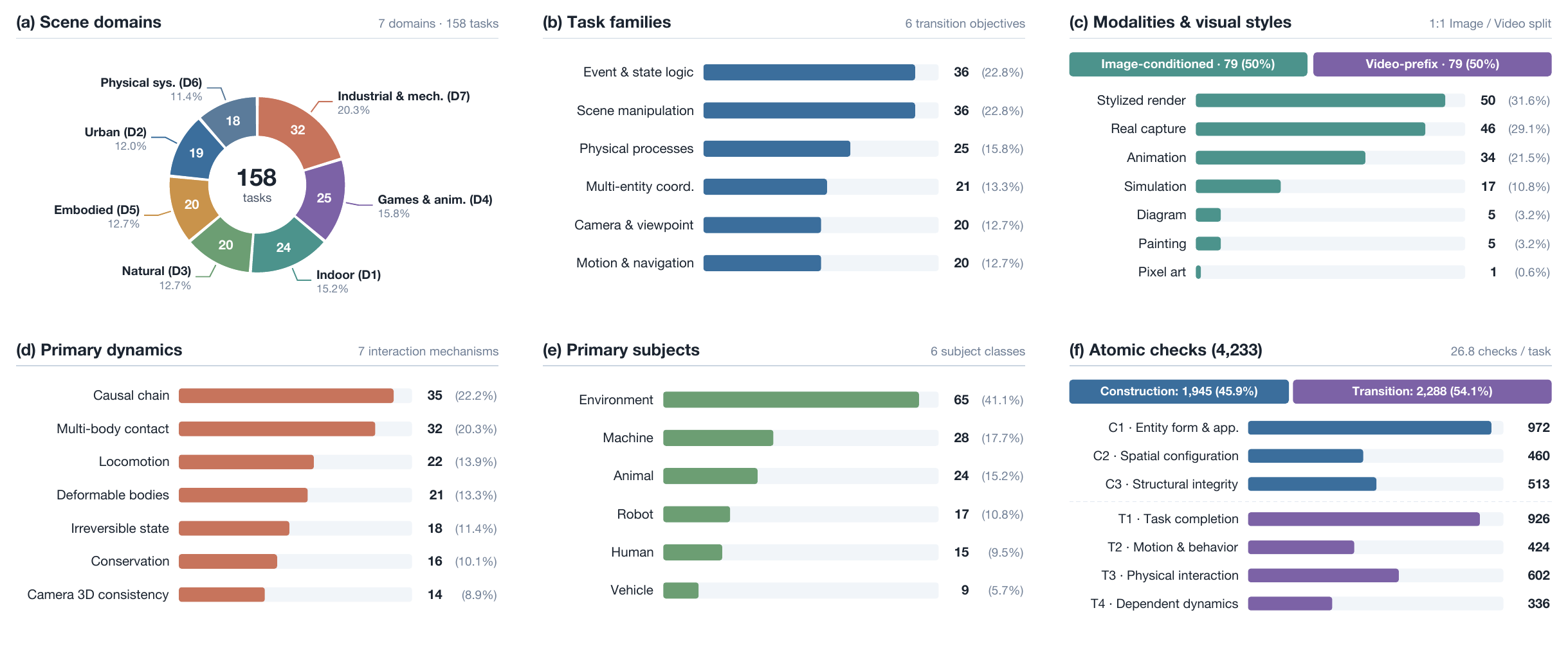}
\caption{Composition of \bench{} across 158 tasks and 4,233 atomic evaluation checks. (a) Seven scene domains. (b) Six task families. (c) 1:1 image/video modality split and seven visual styles. (d) Seven primary dynamics mechanisms. (e) Six primary subject classes. (f) Atomic check counts across World Construction (C1--C3: 1,945) and World Transition (T1--T4: 2,288).}
\label{fig:composition}
\end{figure}

\paragraph{Hybrid verification in isolation.}
Grading runs once per rollout inside a fresh container that the agent never accesses. After binding the declared objects in \texttt{scene.blend} through \texttt{object\_map.json}, the verifier runs deterministic Blender Python checks directly on the submitted scene graph wherever a task registers them, and their valid binary verdicts take precedence. The remaining visual and temporal checks are graded by a fixed vision-language judge (\texttt{GPT-6.2-sol} at \texttt{medium} reasoning effort in \texttt{Codex} 0.163.0), which inspects off-axis diagnostic 3D renders of \texttt{scene.blend} alongside coarse overview strips and dense frame windows around $t = \tau$ and key contacts. Proximity alone never counts as force transmission, independently keyframed parts do not establish mechanical coupling unless verified, and agent logs or object names carry no evidentiary weight.

\subsection{Task Coverage and Statistics}
\label{sec:statistics}

\bench{} contains 158 frozen tasks divided into 79 still-image tasks and 79 continuous video-prefix tasks with prefix durations $\tau \in [3.0, 6.0]$\,s (median $5.0$\,s). As summarized in Figure~\ref{fig:composition}, the corpus spans seven scene domains, which we index as D1--D7 throughout: indoor scenes (D1, 24), urban and public spaces (D2, 19), natural environments (D3, 20), games and animated worlds (D4, 25), embodied interaction (D5, 20), physical systems (D6, 18), and industrial and mechanical systems (D7, 32). These are crossed with six task families: event and state logic (36), scene manipulation (36), physical processes (25), multi-entity coordination (21), camera and viewpoint control (20), and motion and navigation (20).

Visual styles (Figure~\ref{fig:composition}c) are led by stylized 3D renders (50), real captures (46), animations (34), and physical simulations (17), supplemented by simultaneous-scene diagrams (5), paintings (5), and pixel art (1). Primary physical dynamics cover causal chains (35), multi-body contact (32), locomotion (22), deformable bodies (21), irreversible state changes (18), conservation (16), and 3D camera consistency (14), while primary subjects span environments (65), machines (28), animals (24), robots (17), humans (15), and vehicles (9). Together, the 158 rubrics comprise 4,233 graded atomic checks (1,945 Construction and 2,288 Transition; Figure~\ref{fig:composition}f).

\section{Experiments}

We evaluate frontier model--harness systems on \bench{} to answer five questions. How far do current systems get, and how does static construction relate to dynamic transition across capability tiers (Section~\ref{sec:main_results})? Do system strengths hold across scene domains, input modalities, task families, and physical mechanisms (Section~\ref{sec:breakdown})? How do scores change when partial credit is tightened to zero-defect grading (Section~\ref{sec:strictness})? How do token usage, run time, and monetary cost relate to modeling quality (Section~\ref{sec:efficiency})? And which check-level failures and scene-level defects explain the score gaps (Sections~\ref{sec:failures} and~\ref{sec:case_studies})?

\subsection{Experimental Setup}
\label{sec:exp_setup}

\paragraph{Evaluated model--harness systems.}
We hold the task containers, verifiers, and judge fixed while varying the evaluated system. Following prior agent benchmarks \citep{frontiervideo2026,jiang2026frontiercowork}, we report complete model--harness pairings rather than bare models, because the harness governs long-horizon planning, headless Blender invocation, visual self-inspection, and context compaction over multi-hour runs. Table~\ref{tab:main_results} lists the eight configurations, each run at the model's highest supported reasoning effort: \texttt{GPT-6.2-Astra} (\texttt{max}) and \texttt{GPT-6.2-sol} (\texttt{max}) in \texttt{Codex}, alongside \texttt{Kimi K3.1 Pro} (\texttt{max}), \texttt{GLM-5.4} (\texttt{max}), \texttt{Qwen4-Max} (\texttt{xhigh}), \texttt{Doubao-Seed-Evolving} (\texttt{max}), \texttt{Qwen4-35B-A3B} (\texttt{xhigh}), and \texttt{DeepSeek V4.1 Flash} (\texttt{max}) in \texttt{Claude Code}.

\paragraph{Rollout and grading environment.}
Every rollout runs in a fresh, network-isolated Harbor container provisioned with 8 vCPUs, 24\,GiB RAM, 20\,GiB local disk, and a pinned headless Blender 4.0.2 build under a 4-hour generation limit (full container and harness details in Appendix~\ref{app:setup}). Agents receive no human intervention and can reach only the inference endpoint of their own model. When a rollout ends, its submitted bundle is copied into a separate 4-vCPU, 24\,GiB grading container (1-hour limit) that runs programmatic Blender verifiers alongside the fixed \texttt{GPT-6.2-sol} (\texttt{medium}, \texttt{Codex} 0.163.0) visual judge across the 4,233 atomic checks. Rollouts that exhaust the 4-hour budget without valid deliverables or emit corrupt media score zero across all parents and remain in the 158-task denominator, whereas verifiable platform or gateway interruptions are rerun so scores measure agent capability under uniform container limits.

\subsection{Overall Performance}
\label{sec:main_results}

\begin{table}[t]
\centering
\caption{Main results on \bench{} across 158 tasks. Scores are task-macro averages on $[0, 100]$; $\ge 80$ reports the percentage of tasks reaching a score of at least 80. Each system runs at its highest supported reasoning effort. The best score in each column is in \textbf{bold}, the second best is \underline{underlined}, and darker shading marks higher values within each column. \textsuperscript{\dag}Open-weight model.}
\label{tab:main_results}
\small
\begingroup
\setlength{\tabcolsep}{4.5pt}
\renewcommand{\arraystretch}{1.24}
\resizebox{\textwidth}{!}{%
\begin{tabular}{cllc cc cccc ccccc}
\toprule
& & & & \multicolumn{2}{c}{\textbf{Overall}} & \multicolumn{4}{c}{\textbf{World Construction}} & \multicolumn{5}{c}{\textbf{World Transition}} \\
\cmidrule(lr){5-6}\cmidrule(lr){7-10}\cmidrule(lr){11-15}
\textbf{\#} & \textbf{System} & \textbf{Harness} & \textbf{Effort} & \textbf{Mean} & $\ge 80$ & \textbf{C} & C1 & C2 & C3 & \textbf{T} & T1 & T2 & T3 & T4 \\
\midrule
1 & \modellogo{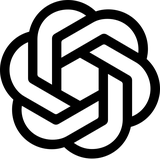}GPT-6.2-Astra & Codex & \texttt{max} & \cellcolor{heatblue!27}\textbf{88.30} & \cellcolor{heatblue!27}\textbf{85.4} & \cellcolor{heatblue!27}\textbf{88.70} & \cellcolor{heatblue!27}\textbf{80.67} & \cellcolor{heatblue!27}\textbf{94.06} & \cellcolor{heatblue!27}\textbf{91.37} & \cellcolor{heatblue!27}\textbf{87.90} & \cellcolor{heatblue!27}\textbf{96.62} & \cellcolor{heatblue!27}\textbf{87.65} & \cellcolor{heatblue!27}\textbf{78.02} & \cellcolor{heatblue!26}\underline{95.11} \\
2 & \modellogo{openai}GPT-6.2-sol & Codex & \texttt{max} & \cellcolor{heatblue!25}\underline{84.58} & \cellcolor{heatblue!24}\underline{74.7} & \cellcolor{heatblue!25}\underline{84.97} & \cellcolor{heatblue!24}\underline{75.70} & \cellcolor{heatblue!26}\underline{91.11} & \cellcolor{heatblue!25}\underline{88.09} & \cellcolor{heatblue!25}\underline{84.19} & \cellcolor{heatblue!26}\underline{94.79} & \cellcolor{heatblue!23}\underline{81.57} & \cellcolor{heatblue!24}\underline{71.31} & \cellcolor{heatblue!27}\textbf{96.17} \\
3 & \modellogo{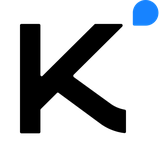}Kimi K3.1 Pro\textsuperscript{\dag} & Claude Code & \texttt{max} & \cellcolor{heatblue!13}62.26 & \cellcolor{heatblue!5}5.7 & \cellcolor{heatblue!12}60.73 & \cellcolor{heatblue!11}57.68 & \cellcolor{heatblue!14}61.31 & \cellcolor{heatblue!11}63.20 & \cellcolor{heatblue!13}63.79 & \cellcolor{heatblue!17}81.71 & \cellcolor{heatblue!11}62.28 & \cellcolor{heatblue!13}50.38 & \cellcolor{heatblue!14}72.74 \\
4 & \modellogo{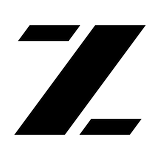}GLM-5.4 & Claude Code & \texttt{max} & \cellcolor{heatblue!8}53.50 & \cellcolor{heatblue!3}1.3 & \cellcolor{heatblue!8}51.62 & \cellcolor{heatblue!9}54.01 & \cellcolor{heatblue!7}44.26 & \cellcolor{heatblue!7}56.61 & \cellcolor{heatblue!8}55.37 & \cellcolor{heatblue!15}77.66 & \cellcolor{heatblue!8}57.11 & \cellcolor{heatblue!8}40.82 & \cellcolor{heatblue!8}60.74 \\
5 & \modellogo{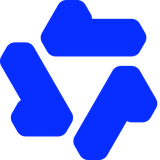}Qwen4-Max & Claude Code & \texttt{xhigh} & \cellcolor{heatblue!7}52.00 & \cellcolor{heatblue!4}2.5 & \cellcolor{heatblue!7}51.16 & \cellcolor{heatblue!6}50.28 & \cellcolor{heatblue!8}47.46 & \cellcolor{heatblue!7}55.75 & \cellcolor{heatblue!7}52.83 & \cellcolor{heatblue!10}71.12 & \cellcolor{heatblue!6}53.59 & \cellcolor{heatblue!7}39.08 & \cellcolor{heatblue!7}59.73 \\
6 & \modellogo{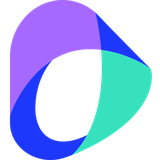}Doubao-Seed-Evolving & Claude Code & \texttt{max} & \cellcolor{heatblue!4}47.14 & \cellcolor{heatblue!3}1.3 & \cellcolor{heatblue!4}44.97 & \cellcolor{heatblue!6}50.59 & \cellcolor{heatblue!3}34.31 & \cellcolor{heatblue!4}50.01 & \cellcolor{heatblue!5}49.30 & \cellcolor{heatblue!7}65.42 & \cellcolor{heatblue!4}51.34 & \cellcolor{heatblue!5}34.78 & \cellcolor{heatblue!5}56.41 \\
7 & \modellogo{qwen-color}Qwen4-35B-A3B\textsuperscript{\dag} & Claude Code & \texttt{xhigh} & \cellcolor{heatblue!4}46.64 & \cellcolor{heatblue!3}0.0 & \cellcolor{heatblue!4}45.08 & \cellcolor{heatblue!5}48.24 & \cellcolor{heatblue!5}37.47 & \cellcolor{heatblue!3}49.53 & \cellcolor{heatblue!4}48.19 & \cellcolor{heatblue!6}64.96 & \cellcolor{heatblue!3}49.22 & \cellcolor{heatblue!4}34.17 & \cellcolor{heatblue!5}55.60 \\
8 & \modellogo{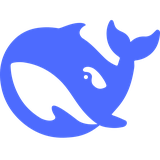}DeepSeek V4.1 Flash\textsuperscript{\dag} & Claude Code & \texttt{max} & \cellcolor{heatblue!3}44.46 & \cellcolor{heatblue!3}0.0 & \cellcolor{heatblue!3}42.80 & \cellcolor{heatblue!3}45.83 & \cellcolor{heatblue!3}33.69 & \cellcolor{heatblue!3}48.90 & \cellcolor{heatblue!3}46.11 & \cellcolor{heatblue!3}60.09 & \cellcolor{heatblue!3}49.86 & \cellcolor{heatblue!3}31.72 & \cellcolor{heatblue!3}52.09 \\
\midrule
& \multicolumn{3}{l}{Mean over evaluated systems} & 59.86 & 21.4 & 58.75 & 57.88 & 55.46 & 62.93 & 60.96 & 76.55 & 61.58 & 47.53 & 68.57 \\
\bottomrule
\end{tabular}%
}
\endgroup
\end{table}

Table~\ref{tab:main_results} reports the leaderboard across World Construction, World Transition, and all seven scoring parents. Three patterns stand out.

\paragraph{Wide stratification in both mean fidelity and task reliability.}
Evaluated systems span 43.8 points from top to bottom (eight-system mean 59.86) and fall into three tiers that we use throughout: a top tier of \texttt{GPT-6.2-Astra} and \texttt{GPT-6.2-sol}, a mid tier of \texttt{Kimi K3.1 Pro}, \texttt{GLM-5.4}, and \texttt{Qwen4-Max}, and a lower tier of \texttt{Doubao-Seed-Evolving}, \texttt{Qwen4-35B-A3B}, and \texttt{DeepSeek V4.1 Flash}. \texttt{GPT-6.2-Astra} with \texttt{Codex} leads overall at 88.30 and ranks first on six of the seven parents, followed by \texttt{GPT-6.2-sol} with \texttt{Codex} at 84.58 (which edges ahead on T4 at 96.17). Together, the two top-tier systems open a gap of more than 22 points over the strongest mid-tier system, \texttt{Kimi K3.1 Pro} (62.26), which is in turn followed by \texttt{GLM-5.4} (53.50) and \texttt{Qwen4-Max} (52.00). The lower tier is tightly clustered: \texttt{Doubao-Seed-Evolving} (47.14), the self-hosted 35B MoE \texttt{Qwen4-35B-A3B} (46.64), and \texttt{DeepSeek V4.1 Flash} (44.46). Task-level reliability diverges even more sharply than the means: the top-tier systems reach high scores on most tasks and never fall below 50, whereas mid-tier systems rarely reach 80 and lower-tier systems fall below 50 on the majority of the benchmark.

\paragraph{Crossover between World Construction and World Transition.}
Comparing $C$ and $T$ reveals a crossover between tiers. Both top-tier systems score slightly higher on World Construction than on World Transition ($88.70$ vs.\ $87.90$ on \texttt{GPT-6.2-Astra}; $84.97$ vs.\ $84.19$ on \texttt{GPT-6.2-sol}): once 3D layout and part attachments are accurately recovered, remaining deductions shift to contact-rich motion. All six mid- and lower-tier systems exhibit the opposite ordering ($C < T$ by $1.7$ to $4.3$ points, including $51.62$ vs.\ $55.37$ on \texttt{GLM-5.4} and $45.08$ vs.\ $48.19$ on \texttt{Qwen4-35B-A3B}). Their scenes explain why: weaker runs often assemble coarse primitive placeholders in distorted 3D layouts that still execute scripted translations or state toggles, earning partial credit on T1 and T4 while failing spatial reconstruction. Reporting $C$ and $T$ separately keeps scripted motion from masking broken 3D geometry.

\paragraph{Spatial configuration cliff and shared physical-causality bottleneck.}
Among the seven parents, lower-tier systems collapse most steeply on \emph{Spatial configuration} (C2), falling by about 60 points from \texttt{GPT-6.2-Astra} (94.06) to \texttt{Doubao-Seed-Evolving} (34.31) and \texttt{DeepSeek V4.1 Flash} (33.69), and well below their own C1 and C3 scores. Inferring consistent 3D depth and camera-relative placement from 2D inputs via code is thus a primary structural barrier for weaker agents, consistent with reported spatial-reasoning gaps in multimodal models \citep{yang2025thinking} and with the difficulty of grounding reasoning in fine-grained visual evidence \citep{jiang2026ttsp}. Once top-tier agents secure global 3D placement, their remaining construction errors concentrate in fine-grained \emph{Entity form and appearance} (C1: 80.67). On World Transition, \emph{Physical interaction and causality} (T3) is the lowest of the four Transition parents for every system and the lowest of all seven parents for seven of the eight (eight-system mean 47.53 vs.\ 76.55 on T1; best 78.02), identifying non-penetrating multi-body contact and causal transmission as the shared frontier bottleneck.

\subsection{Variation Across Domains, Modalities, and Task Axes}
\label{sec:breakdown}

\begin{figure}[t]
\centering
\includegraphics[width=\textwidth]{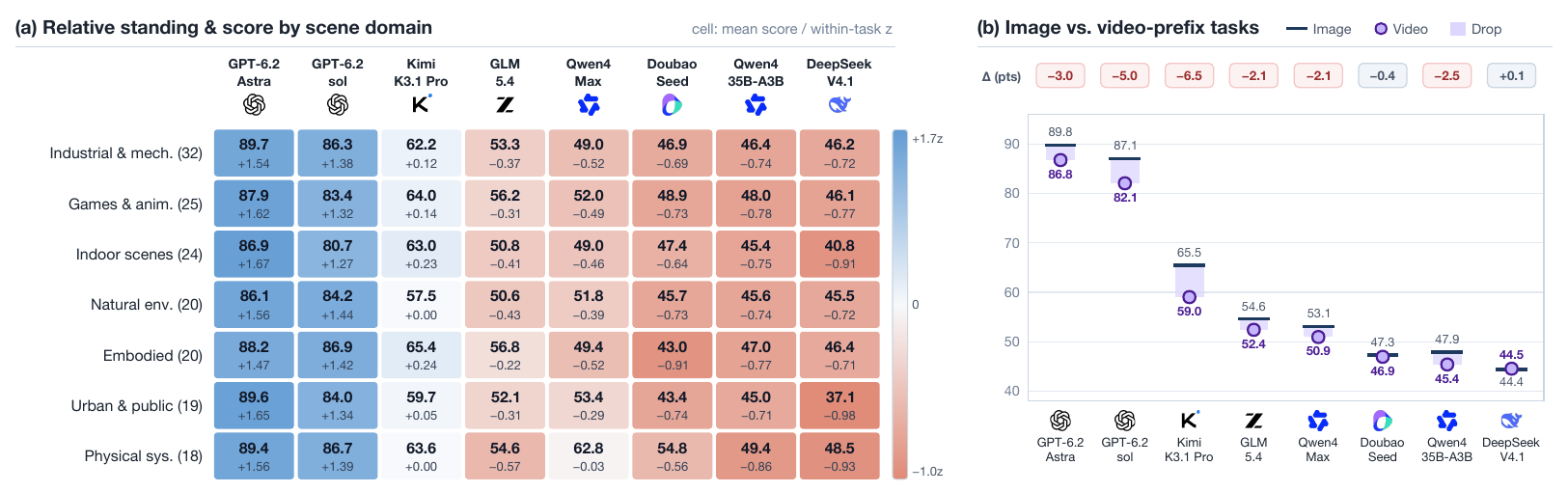}
\caption{Performance across scene domains and input modalities. (a) Mean domain score (top number) and within-task relative $z$-score over all 158 tasks (bottom number, shaded from coral to blue; row maximum in bold). (b) Mean score on image-conditioned tasks (horizontal bar) versus continuous video-prefix tasks (circle), with shaded drop and point difference $\Delta$ at top.}
\label{fig:domain_radar}
\end{figure}

\begin{figure}[t]
\centering
\includegraphics[width=\textwidth]{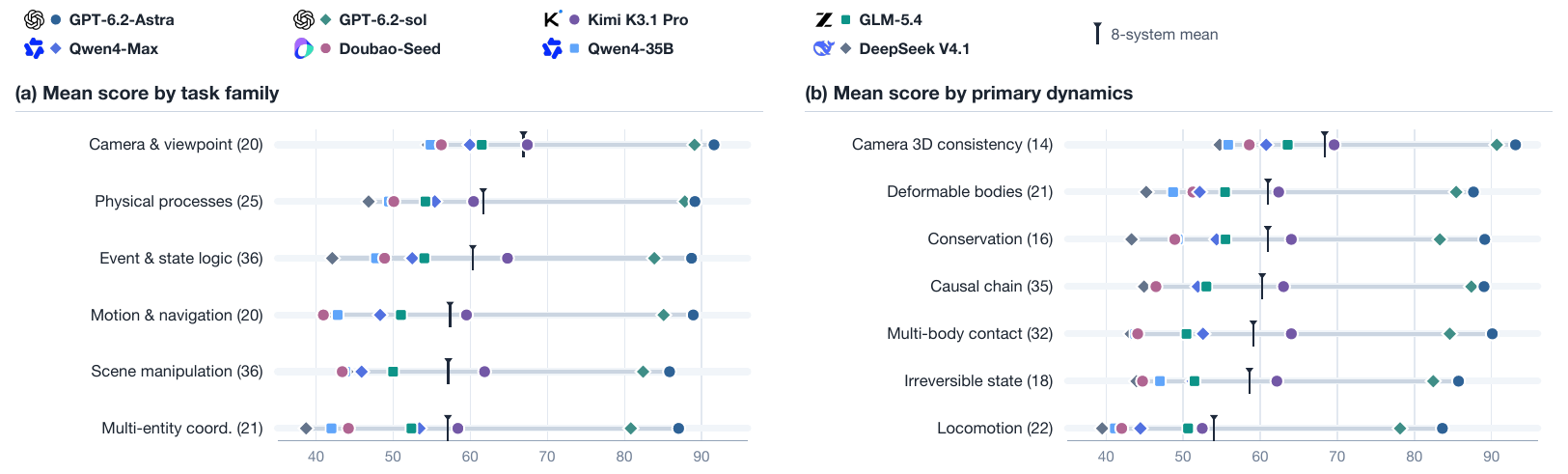}
\caption{Score distributions across (a) the six task families and (b) the seven primary dynamics mechanisms, ordered from highest to lowest eight-system mean (vertical tick). Gray bars span the inter-system range.}
\label{fig:task_tracks}
\end{figure}

\paragraph{Relative standing across scene domains.}
Because raw domain averages mix intrinsic task difficulty with model capability, Figure~\ref{fig:domain_radar}a pairs each system's raw domain score with its mean within-task $z$-score $z_{im} = (s_{im} - \mu_i)/\sigma_i$ over all 158 tasks. System ordering is highly stable across domains: \texttt{GPT-6.2-Astra} ($+1.47$ to $+1.67\sigma$) and \texttt{GPT-6.2-sol} ($+1.27$ to $+1.44\sigma$) stand more than $1.25$ standard deviations above the eight-system field in every domain. \texttt{GPT-6.2-Astra} peaks on structured industrial mechanisms (D7: 89.7) and urban scenes (D2: 89.6), while \texttt{GPT-6.2-sol} is lowest on cluttered indoor rooms (D1: 80.7). Mid-tier systems show complementary specialization: \texttt{Qwen4-Max} jumps to 62.8 ($-0.03\sigma$) on clean, isolated physical-system setups (D6) yet drops to 49.0 on multi-part industrial and indoor scenes (D7, D1), whereas \texttt{GLM-5.4} outperforms \texttt{Qwen4-Max} on embodied interaction (D5: 56.8, $-0.22\sigma$) and animated worlds (D4: 56.2) while trailing it on D6 (54.7), and \texttt{Kimi K3.1 Pro} sits at or above the field average in every domain (peaking at $+0.24\sigma$, 65.4 on D5).

\paragraph{Generalization from still images to continuous video prefixes.}
Figure~\ref{fig:domain_radar}b compares the 79 image-conditioned tasks against the 79 continuous video-prefix tasks. Across all top- and mid-tier systems as well as \texttt{Qwen4-35B-A3B}, video prefixes consistently reduce mean scores by 2.1 to 6.5 points ($-3.0$ on \texttt{GPT-6.2-Astra}, $-5.0$ on \texttt{GPT-6.2-sol}, $-6.5$ on \texttt{Kimi K3.1 Pro}, $-2.2$ on \texttt{GLM-5.4}, $-2.1$ on \texttt{Qwen4-Max}, and $-2.5$ on \texttt{Qwen4-35B-A3B}), reflecting the dual burden of reconstructing 3D motion over $[0, \tau]$ and preserving velocities and states across $t = \tau$. \texttt{Doubao-Seed-Evolving} and \texttt{DeepSeek V4.1 Flash} score almost identically on both modalities, as severe spatial collapse already dominates their errors on single images. Across visual styles, clean stylized renders and simulations yield 4 to 8 points higher eight-system means than real captures and animations, where complex lighting or non-perspective projection complicates depth inference (full visual-style and primary-subject tables in Appendix~\ref{app:breakdown}).

\paragraph{Task families and physical dynamics.}
Along task families (Figure~\ref{fig:task_tracks}a), \emph{Camera and viewpoint} tasks score highest across every tier (eight-system mean 66.9; 91.6 on \texttt{GPT-6.2-Astra}), since orbital and fly-through shots reduce to analytical 3D camera trajectories once static layout is built. \emph{Multi-entity coordination} (57.1) and \emph{Scene manipulation} (57.2) are the hardest families, as they require sustained collision clearance and multi-stage contact handoffs. Along primary dynamics (Figure~\ref{fig:task_tracks}b), \emph{3D camera consistency} leads (68.4), whereas \emph{locomotion} is the lowest-scoring mechanism (54.0) for seven of the eight systems, followed by \emph{irreversible state changes} (58.6), because these tasks demand multi-joint kinematic coordination or permanent topological updates.

\subsection{Sensitivity to Scoring Strictness}
\label{sec:strictness}

\begin{table}[t]
\centering
\caption{Sensitivity of \bench{} scores to rubric credit strictness across 158 tasks. \emph{Graded} uses official partial credits ($1.0 / 0.5 / 0.25 / 0$); \emph{Major-Zero} zeroes major defects ($1.0 / 0.5 / 0 / 0$); \emph{Strict Binary} credits only fully met checks ($1.0 / 0 / 0 / 0$). \emph{Perfect (\%)} reports the percentage of tasks scoring 100 across all checks in $C$, $T$, and overall. \textsuperscript{\dag}Open-weight model.}
\label{tab:strictness}
\small
\begingroup
\setlength{\tabcolsep}{4.8pt}
\renewcommand{\arraystretch}{1.24}
\resizebox{\textwidth}{!}{%
\begin{tabular}{l ccc ccc ccc ccc}
\toprule
& \multicolumn{3}{c}{\textbf{Graded (Official)}} & \multicolumn{3}{c}{\textbf{Major-Zero}} & \multicolumn{3}{c}{\textbf{Strict Binary}} & \multicolumn{3}{c}{\textbf{Perfect (\%)}} \\
\cmidrule(lr){2-4}\cmidrule(lr){5-7}\cmidrule(lr){8-10}\cmidrule(lr){11-13}
\textbf{System} & \textbf{Mean} & C & T & \textbf{Mean} & C & T & \textbf{Mean} & C & T & C & T & \textbf{All} \\
\midrule
\modellogo{openai}GPT-6.2-Astra & \cellcolor{heatblue!27}\textbf{88.30} & \cellcolor{heatblue!27}\textbf{88.70} & \cellcolor{heatblue!27}\textbf{87.90} & \cellcolor{heatblue!27}\textbf{87.07} & \cellcolor{heatblue!27}\textbf{87.51} & \cellcolor{heatblue!27}\textbf{86.63} & \cellcolor{heatblue!27}\textbf{81.47} & \cellcolor{heatblue!27}\textbf{80.19} & \cellcolor{heatblue!27}\textbf{82.76} & \cellcolor{heatblue!27}\textbf{11.4} & \cellcolor{heatblue!27}\textbf{14.6} & \cellcolor{heatblue!27}\textbf{2.5} \\
\modellogo{openai}GPT-6.2-sol & \cellcolor{heatblue!25}\underline{84.58} & \cellcolor{heatblue!25}\underline{84.97} & \cellcolor{heatblue!25}\underline{84.19} & \cellcolor{heatblue!25}\underline{82.61} & \cellcolor{heatblue!25}\underline{82.98} & \cellcolor{heatblue!25}\underline{82.25} & \cellcolor{heatblue!25}\underline{76.31} & \cellcolor{heatblue!25}\underline{74.50} & \cellcolor{heatblue!25}\underline{78.12} & \cellcolor{heatblue!15}\underline{5.7} & \cellcolor{heatblue!18}\underline{8.9} & \cellcolor{heatblue!3}0.0 \\
\modellogo{kimi-color}Kimi K3.1 Pro\textsuperscript{\dag} & \cellcolor{heatblue!13}62.26 & \cellcolor{heatblue!12}60.73 & \cellcolor{heatblue!13}63.79 & \cellcolor{heatblue!13}55.15 & \cellcolor{heatblue!13}52.71 & \cellcolor{heatblue!13}57.59 & \cellcolor{heatblue!11}46.43 & \cellcolor{heatblue!11}40.56 & \cellcolor{heatblue!12}52.30 & \cellcolor{heatblue!4}0.6 & \cellcolor{heatblue!3}0.0 & \cellcolor{heatblue!3}0.0 \\
\modellogo{glm}GLM-5.4 & \cellcolor{heatblue!8}53.50 & \cellcolor{heatblue!8}51.62 & \cellcolor{heatblue!8}55.37 & \cellcolor{heatblue!8}43.05 & \cellcolor{heatblue!7}39.31 & \cellcolor{heatblue!8}46.78 & \cellcolor{heatblue!6}35.24 & \cellcolor{heatblue!6}28.58 & \cellcolor{heatblue!7}41.90 & \cellcolor{heatblue!3}0.0 & \cellcolor{heatblue!4}0.6 & \cellcolor{heatblue!3}0.0 \\
\modellogo{qwen-color}Qwen4-Max & \cellcolor{heatblue!7}52.00 & \cellcolor{heatblue!7}51.16 & \cellcolor{heatblue!7}52.83 & \cellcolor{heatblue!7}42.30 & \cellcolor{heatblue!8}40.02 & \cellcolor{heatblue!7}44.58 & \cellcolor{heatblue!6}35.10 & \cellcolor{heatblue!6}30.35 & \cellcolor{heatblue!6}39.84 & \cellcolor{heatblue!3}0.0 & \cellcolor{heatblue!3}0.0 & \cellcolor{heatblue!3}0.0 \\
\modellogo{doubao-color}Doubao-Seed-Evolving & \cellcolor{heatblue!4}47.14 & \cellcolor{heatblue!4}44.97 & \cellcolor{heatblue!5}49.30 & \cellcolor{heatblue!4}34.99 & \cellcolor{heatblue!4}29.77 & \cellcolor{heatblue!5}40.22 & \cellcolor{heatblue!4}29.49 & \cellcolor{heatblue!3}22.83 & \cellcolor{heatblue!5}36.15 & \cellcolor{heatblue!3}0.0 & \cellcolor{heatblue!4}0.6 & \cellcolor{heatblue!3}0.0 \\
\modellogo{qwen-color}Qwen4-35B-A3B\textsuperscript{\dag} & \cellcolor{heatblue!4}46.64 & \cellcolor{heatblue!4}45.08 & \cellcolor{heatblue!4}48.19 & \cellcolor{heatblue!4}34.27 & \cellcolor{heatblue!4}29.90 & \cellcolor{heatblue!4}38.63 & \cellcolor{heatblue!3}28.36 & \cellcolor{heatblue!3}22.37 & \cellcolor{heatblue!4}34.36 & \cellcolor{heatblue!4}0.6 & \cellcolor{heatblue!3}0.0 & \cellcolor{heatblue!3}0.0 \\
\modellogo{deepseek-color}DeepSeek V4.1 Flash\textsuperscript{\dag} & \cellcolor{heatblue!3}44.46 & \cellcolor{heatblue!3}42.80 & \cellcolor{heatblue!3}46.11 & \cellcolor{heatblue!3}32.66 & \cellcolor{heatblue!3}28.46 & \cellcolor{heatblue!3}36.87 & \cellcolor{heatblue!3}27.55 & \cellcolor{heatblue!3}22.24 & \cellcolor{heatblue!3}32.86 & \cellcolor{heatblue!4}0.6 & \cellcolor{heatblue!3}0.0 & \cellcolor{heatblue!3}0.0 \\
\midrule
Mean over evaluated systems & 59.86 & 58.75 & 60.96 & 51.51 & 48.83 & 54.19 & 44.99 & 40.20 & 49.79 & 2.4 & 3.1 & 0.3 \\
\bottomrule
\end{tabular}%
}
\endgroup
\end{table}

The official protocol grants partial credit for minor ($0.5$) and major ($0.25$) defects to distinguish near-complete 4D worlds from broken scenes, so a high graded mean does not imply defect-free execution. Table~\ref{tab:strictness} replays every atomic judgment under the \emph{Major-Zero} and \emph{Strict Binary} schedules, yielding two findings. First, removing major-defect credit barely changes top-tier scores (\texttt{GPT-6.2-Astra} drops by only $1.2$ points), whereas mid- and lower-tier systems lose $7.1$ to $12.4$ points (\texttt{GLM-5.4}: $-10.45$; \texttt{Qwen4-35B-A3B}: $-12.37$), confirming that much of their graded credit comes from approximate, severely flawed attempts. Second, under Strict Binary grading, the eight-system mean falls from $59.86$ to $44.99$, with World Construction dropping far more steeply than World Transition ($58.75 \to 40.20$ vs.\ $60.96 \to 49.79$). Under binary grading, even \texttt{GPT-6.2-Astra} and \texttt{GPT-6.2-sol} score lower on $C$ than on $T$, showing that their remaining imperfections are predominantly minor geometric and appearance details rather than dynamic errors. Passing every check of a task remains rare (2.5\% of tasks for \texttt{GPT-6.2-Astra} and none for any other system), leaving wide headroom on \bench{}.

\subsection{Resource Use and Pareto Efficiency}
\label{sec:efficiency}

\begin{figure}[t]
\centering
\includegraphics[width=\textwidth]{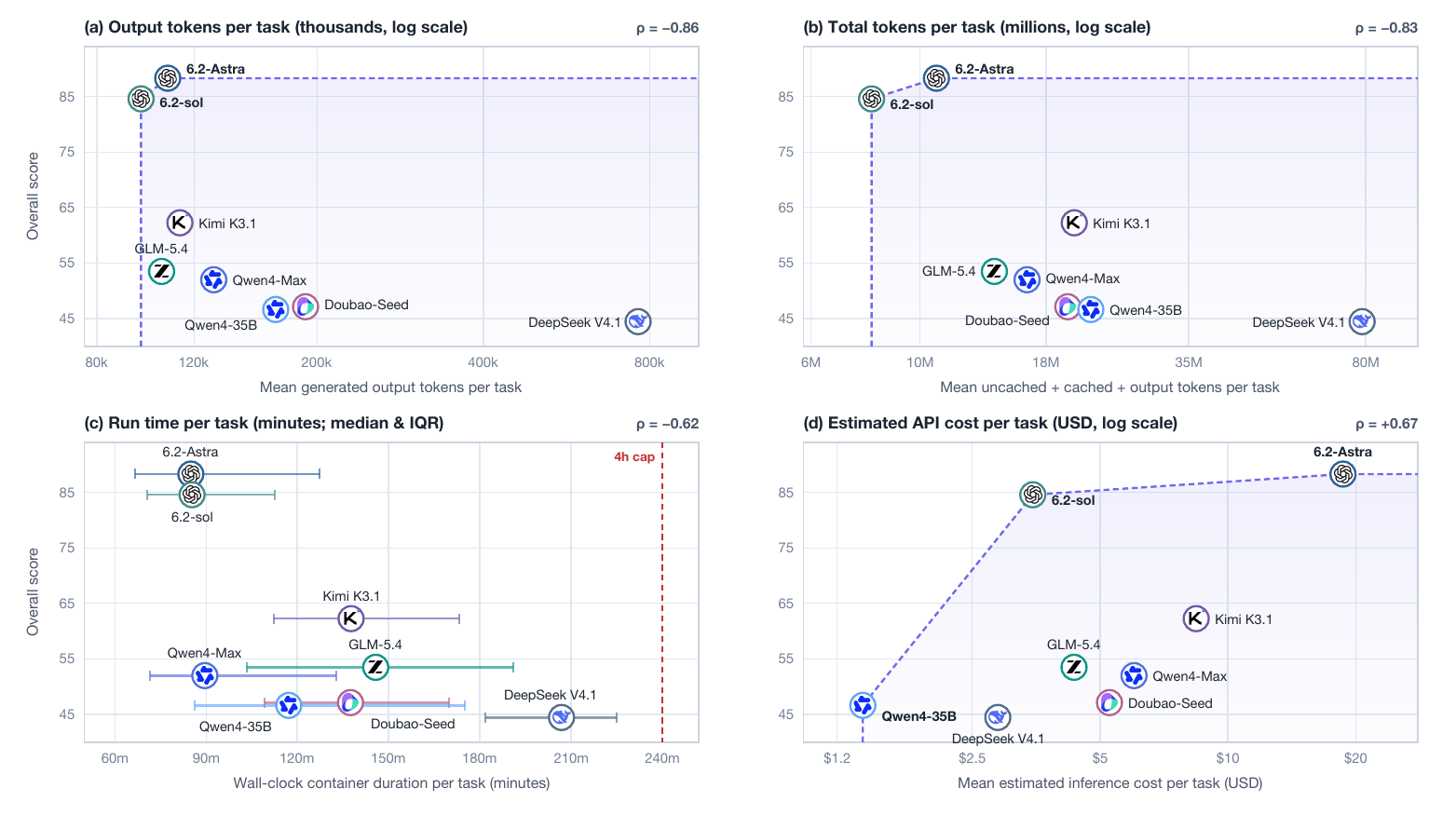}
\caption{Mean score against per-task resource use across four axes, with Spearman rank correlation $\rho$ at top right and dashed Pareto envelopes. (a) Generated output tokens (thousands, log scale). (b) Total input, cached, and output tokens (millions, log scale). (c) Container run time (median and interquartile range in minutes; red line marks the 4-hour budget). (d) Estimated API cost (USD, log scale) under public list pricing.}
\label{fig:pareto}
\end{figure}

Figure~\ref{fig:pareto} plots score against four per-task resource measures recorded by the harness: output tokens, total tokens, wall-clock run time, and estimated API cost (full accounting in Appendix~\ref{app:breakdown}).

\paragraph{Higher fidelity does not come from larger token or time budgets.}
Across the eight systems, output token volume ($\rho = -0.86$; Figure~\ref{fig:pareto}a), total token volume ($\rho = -0.83$; Figure~\ref{fig:pareto}b), and median container run time ($\rho = -0.62$; Figure~\ref{fig:pareto}c) all correlate \emph{negatively} with score on \bench{}. The two top-tier systems form the entire token Pareto frontier and also finish fastest. Among the remaining systems, \texttt{GLM-5.4} is concise in output yet runs considerably longer, and the compact \texttt{Qwen4-35B-A3B} slightly outperforms \texttt{DeepSeek V4.1 Flash} with a fraction of its token volume. At the opposite extreme, \texttt{DeepSeek V4.1 Flash} generates by far the most tokens and runs close to the four-hour ceiling, yet ranks last. Rollout logs illustrate the difference: top-tier runs actively gather visual evidence, in the spirit of active multimodal agents \citep{jiang2026vista}, rendering orthogonal diagnostic views early to fix global 3D coordinates before animating, whereas weaker runs fall into single-view repair loops in which fixing one local constraint breaks a neighboring spatial interface.

\paragraph{Inference cost frontier.}
In contrast to token volume, monetary cost correlates positively with score ($\rho = +0.67$; Figure~\ref{fig:pareto}d, estimated from public vendor list prices excluding unreported cache-write surcharges), since per-token API prices and cache-read discounts differ by nearly two orders of magnitude across providers. Three non-dominated systems span the cost frontier: \texttt{Qwen4-35B-A3B} (priced at public list rates for its self-hosted endpoint), \texttt{GPT-6.2-sol}, and \texttt{GPT-6.2-Astra}. Moving from \texttt{Qwen4-35B-A3B} to \texttt{GPT-6.2-sol} yields the largest quality gain for a small additional cost and dominates every mid-tier system in both cost and quality, while advancing to \texttt{GPT-6.2-Astra} buys the final few points at several times the price.

\subsection{Atomic Failure Mode Taxonomy}
\label{sec:failures}

\begin{figure}[t]
\centering
\includegraphics[width=\textwidth]{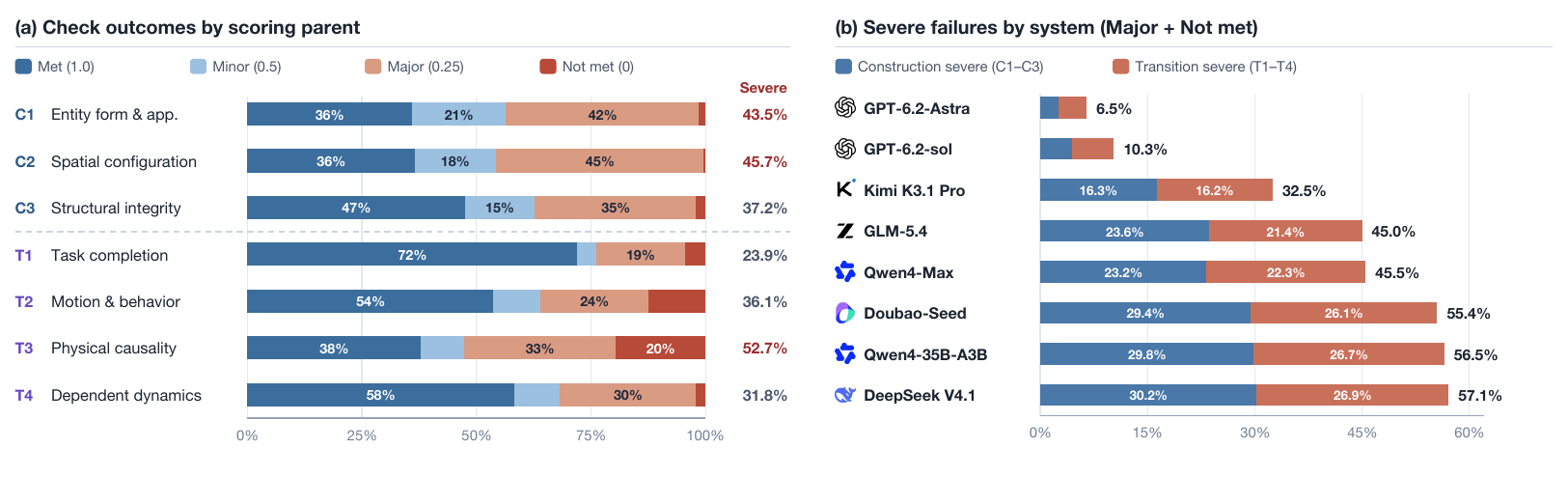}
\caption{Atomic-check outcome and failure profile across all graded judgments of the eight systems. (a) Four-tier check outcome distribution across the seven scoring parents, with severe failure rate (Major defect plus Not met) at right. (b) Severe failure rate per system decomposed into World Construction (C1--C3, blue) and World Transition (T1--T4, coral) contributions.}
\label{fig:failure_taxonomy}
\end{figure}

Figure~\ref{fig:failure_taxonomy} connects leaderboard gaps to check-level verdicts. Pooled across all graded judgments of the eight systems (Figure~\ref{fig:failure_taxonomy}a), severe defects (\texttt{major\_defect} or zero-credit \texttt{not\_met}) concentrate in \emph{Physical causality} (T3: 52.7\%, including a 19.7\% complete-miss rate), \emph{Spatial configuration} (C2: 45.7\%), and \emph{Entity form} (C1: 43.5\%), whereas \emph{Task completion} is satisfied most reliably (T1: 72.1\% fully met). Across systems (Figure~\ref{fig:failure_taxonomy}b), total severe failure rates rise nearly ninefold from the top tier to the lower tier, from 6.5\% on \texttt{GPT-6.2-Astra} to 57.1\% on \texttt{DeepSeek V4.1 Flash}. Splitting severe failures into Construction and Transition mirrors the leaderboard crossover: Transition accounts for 60\% of \texttt{GPT-6.2-Astra}'s rare severe errors ($3.9\%$ vs.\ $2.6\%$ Construction), whereas Construction overtakes Transition as the dominant failure source for every mid- and lower-tier system. Notably, \texttt{GLM-5.4} and \texttt{Qwen4-Max} pass more than 90\% of deterministic Blender program checks while receiving severe verdicts on more than 40\% of visual checks, confirming that agents satisfy basic scene-graph contracts long before achieving 3D physical fidelity. Inspecting the delivered scenes reveals four recurring failure modes:

\begin{enumerate}
    \item \textbf{View-dependent 2D silhouettes and primitive collapse (C1, C2).} Weaker runs replace open cavities, cutaway shells, and articulated linkages with boxes or cylinders sized to match the opening camera silhouette, or wrap flat colored bands around closed solids.
    \item \textbf{Off-axis depth drift and floating 3D assembly (C2, C3).} Because one 2D view leaves depth ambiguous, agents that skip multi-view self-renders routinely misplace objects along the viewing ray, flip perspective, or leave props floating in mid-air while appearing aligned at $t = 0$. Off-axis diagnostic renders expose most of these severe C1--C3 deductions.
    \item \textbf{Swept-volume interpenetration and unsupported transport (C3, T2, T3).} Even when start and end poses are collision-free, linear keyframe interpolation drives robot arms, doors, or carried props straight through solid shelves and walls, snaps joint angles in a single frame, or translates objects without hand contact.
    \item \textbf{Decoupled causality, geometric fake deformation, and $\tau$-boundary resets (T1, T3, T4).} On physical and video-prefix tasks, weaker scripts spawn downstream effects without causal contact (such as scaling an oval floor puddle without rim overflow), approximate fluids with popping bevel strips that violate volume conservation, or reset velocities and states across $t = \tau$; untriggered conditional checks concentrate in T3 and T4.
\end{enumerate}

\subsection{Qualitative Case Studies}
\label{sec:case_studies}

\begin{figure}[!t]
\centering
\includegraphics[width=\textwidth]{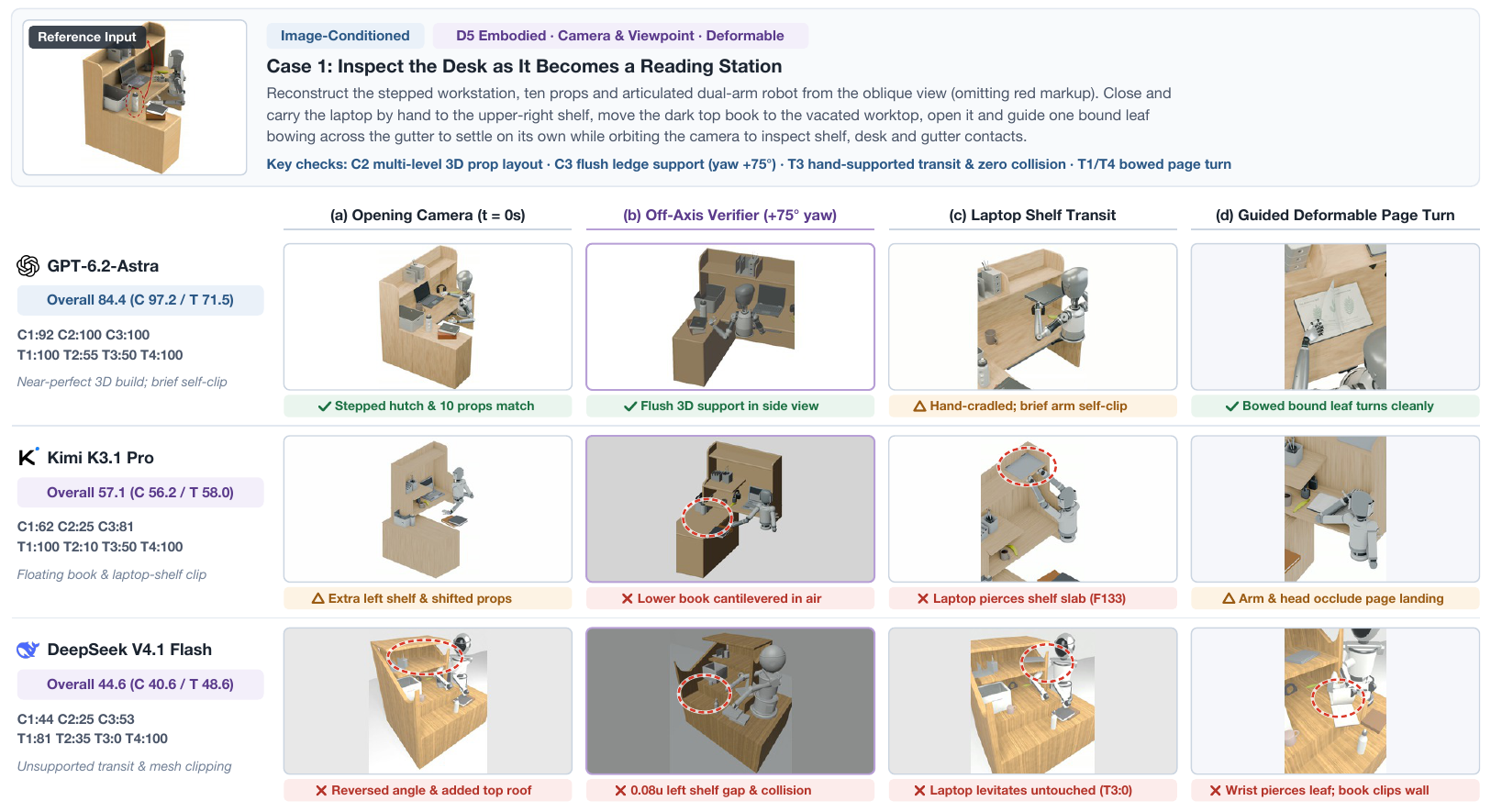}
\caption{Qualitative comparison on an image-conditioned embodied task (\emph{Inspect the Desk as It Becomes a Reading Station}; source adapted from Geng et al., \emph{Biomimetics} 2024, CC BY 4.0). Columns show (a) the opening camera render, (b) the verifier's off-axis $+75^\circ$ render of \texttt{scene.blend}, (c) closed-laptop transport to the upper-right shelf, and (d) guided deformable page turning. Dashed red rings mark key 3D and physical defects.}
\label{fig:case_image}
\end{figure}

\begin{figure}[!t]
\centering
\includegraphics[width=\textwidth]{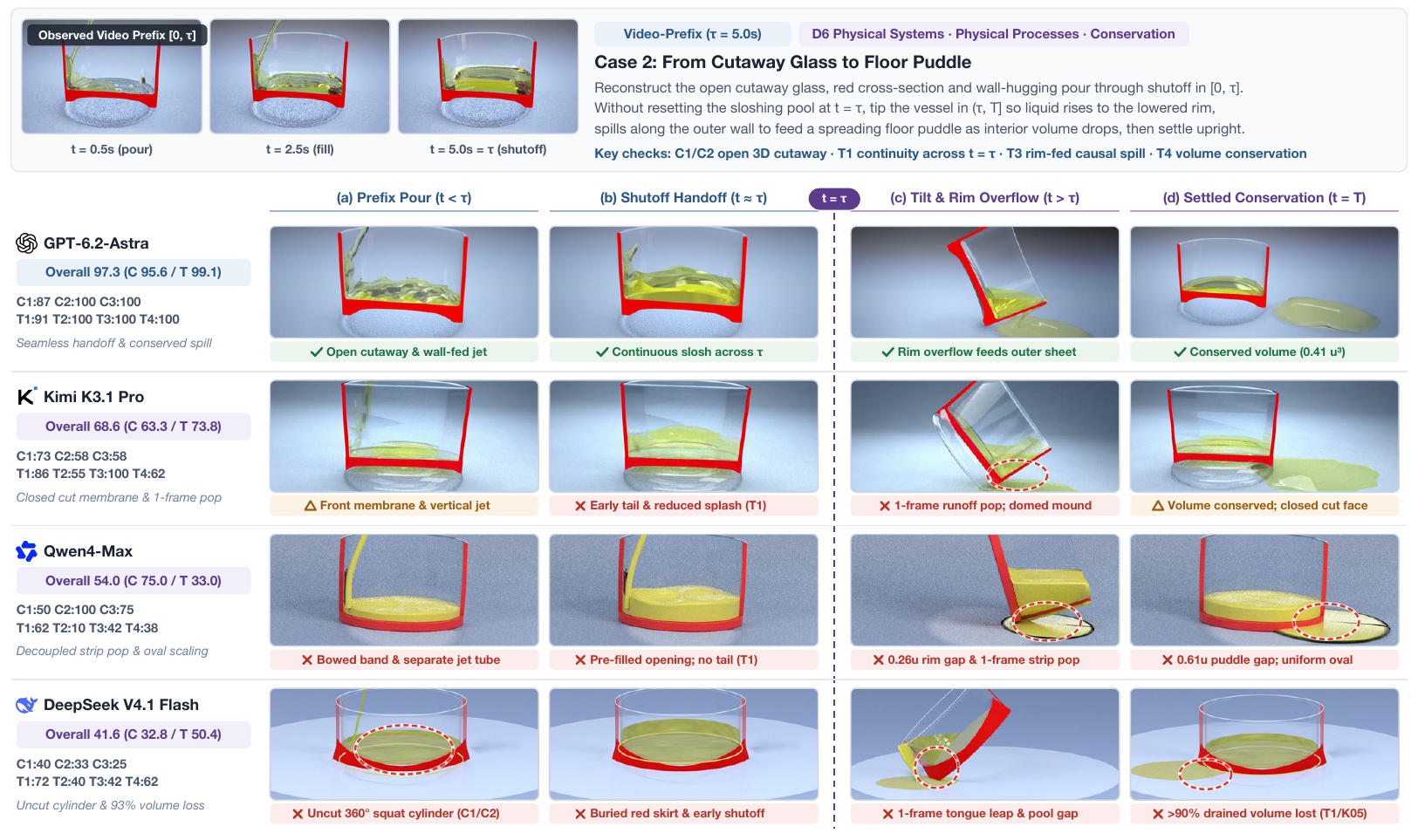}
\caption{Qualitative comparison on a continuous video-prefix physical task (\emph{From Cutaway Glass to Floor Puddle}, $\tau = 5.0$\,s; source from Morgenroth, Zenodo 5517314, CC BY 4.0). Columns left of the dashed $t = \tau$ line evaluate 3D prefix reconstruction and shutoff continuity; columns right of $t = \tau$ evaluate vessel tipping, rim-fed overflow, and volume conservation. Dashed red rings highlight geometric shortcuts and causal breaks.}
\label{fig:case_video}
\end{figure}

Figures~\ref{fig:case_image} and~\ref{fig:case_video} illustrate these failure modes on two representative tasks: image-conditioned embodied manipulation (D5) and video-conditioned fluid conservation (D6).

\paragraph{Case 1: Image-conditioned 3D assembly and off-axis verification.}
In Figure~\ref{fig:case_image}, the agent must rebuild a stepped wooden workstation, ten props, and a dual-arm robot from an oblique image (ignoring red annotation arrows). It must then close and carry the laptop by hand onto the upper-right shelf, move the dark top book to the vacated worktop, open it, and guide one bound page bowing across the gutter while orbiting the camera to inspect contacts. \texttt{GPT-6.2-Astra} (overall 84.4, $C$: 97.2) builds an accurate 3D workstation: the $+75^\circ$ verifier view (Figure~\ref{fig:case_image}b) confirms flush ledge support for the hutch and stacked books, both hands cradle the closed laptop onto the shelf (Figure~\ref{fig:case_image}c), and fingertips bow a bound leaf smoothly across the gutter (Figure~\ref{fig:case_image}d); its transition deductions trace mainly to a brief elbow flip and forearm self-intersection during book pickup. \texttt{Kimi K3.1 Pro} (overall 57.1) shows how opening-camera alignment hides 3D defects: it adds a spurious left shelf, leaves the lower book cantilevered in empty air in the $+75^\circ$ view, drives the laptop straight up through the solid wooden shelf slab (Figure~\ref{fig:case_image}c), and blocks the landing page behind the robot's head and arm. \texttt{DeepSeek V4.1 Flash} (overall 44.6) fails both spatial layout and contact causality: it reverses the desk angle, adds an enclosing roof, levitates the laptop onto the shelf untouched by either hand ($T3 = 0$; Figure~\ref{fig:case_image}c), and pierces the wrist through the page while clipping the book into the side panel.

\paragraph{Case 2: Video-prefix continuity, rim-fed causality, and volume conservation.}
In Figure~\ref{fig:case_video}, the agent observes a 5.0-second prefix of liquid pouring into an open cutaway glass with a red cross-section plane until shutoff, and must continue past $t = \tau$ by tipping the glass so the sloshing pool banks over the lowered lip, runs down the exterior wall into a spreading floor puddle, and settles upright with conserved total volume. \texttt{GPT-6.2-Astra} (overall 97.3) models the open 3D cutaway cavity and wall-hugging jet, carries the sloshing surface seamlessly across $t = \tau$, folds runoff continuously over the tilted lip, and conserves total mesh volume ($0.41\,\text{u}^3$) between the depleted interior pool and floor puddle. \texttt{Kimi K3.1 Pro} (overall 68.6) conserves post-shutoff volume, but seals the open cutaway face with a transparent membrane, deletes the still-falling stream at $t = \tau$ instead of letting it drain after shutoff, and pops a full-height outer runoff strip in a single frame before forming a steep floor mound. \texttt{Qwen4-Max} (overall 54.0, $T$: 33.0) exemplifies decoupled geometric shortcuts: during tilt, the interior block never reaches the cut rim ($0.26\,\text{u}$ gap), a bevel strip pops instantaneously underneath, and a dark-rimmed oval spawns across a $0.61\,\text{u}$ air gap and scales uniformly on the floor. \texttt{DeepSeek V4.1 Flash} (overall 41.6) replaces the cutaway vessel with an uncut $360^\circ$ squat cylinder wrapped in a red band, pops a one-frame tongue off the rim while the pool stays flat, and loses over 90\% of the drained volume.

\FloatBarrier
\section{Limitations}

Our study has four main limitations. First, while \bench{} combines programmatic Blender inspection with a fixed multi-view VLM judge, visual evaluation remains bounded by judge perception and cannot certify unobservable physical quantities such as contact forces, friction coefficients, or mass distributions. Second, because keyframes, rigs, constraints, procedural scripts, and physical solvers are all admissible, a high score certifies an editable 3D scene that satisfies all observable structural and temporal obligations, not a general-purpose physics engine. Third, each score reflects a specific model--harness pairing (\texttt{Codex} or \texttt{Claude Code}) inside a single CPU container under a 4-hour budget; cross-harness ablations, GPU rendering budgets, and end-to-end replay from \texttt{generate.py} are left to future work. Finally, the 158 tasks form a curated benchmark screened for visual legibility and documented redistribution rights rather than a random web sample.

\section{Conclusion}

We introduced \bench{}, a benchmark of image-conditioned and video-prefix tasks for evaluating coding agents on visually grounded, executable 4D world modeling. By pairing goal-focused, plan-free specifications with a sealed hybrid verifier of graded atomic checks across World Construction and World Transition, \bench{} tests whether an agent can build an editable 3D world that both honors the observed structure and sustains coherent, history-constrained evolution. Our evaluation of frontier model--harness systems reveals a wide capability gap, a crossover between Construction and Transition errors across model tiers, a pronounced 3D spatial-layout cliff in weaker systems, a shared bottleneck in contact-rich physical causality, and a large remaining gap to defect-free execution. Because the strongest systems are also the most economical in tokens and run time, advancing executable 4D world modeling calls for stronger 3D spatial grounding, closed-loop multi-view verification, and physically coupled code synthesis rather than larger budgets alone.

\begingroup
\setlength{\bibsep}{3.0pt}
\small
\bibliographystyle{assets/unsrtnat}
\bibliography{paper}
\endgroup

\clearpage
\appendix

\section{Scoring Protocol and Seven-Parent Rubric Specification}
\label{app:rubric}

Every task in \bench{} populates all seven scoring parents across World Construction (C1--C3) and World Transition (T1--T4), yielding 4,233 frozen atomic checks across 158 tasks (26.8 checks per task on average). Table~\ref{tab:rubric_parents} summarizes the evaluation scope, check counts by importance tier, and parent aggregation weights.

\begin{table}[ht]
\centering
\caption{Seven-parent rubric structure across all 158 tasks (4,233 atomic checks). Importance weights are $w_j = 3$ (Core), $w_j = 2$ (Standard), and $w_j = 1$ (Auxiliary). Dimension weights specify each parent's contribution to $C_i$ or $T_i$ in Equation~\eqref{eq:dim_scores}.}
\label{tab:rubric_parents}
\small
\begingroup
\setlength{\tabcolsep}{4.8pt}
\renewcommand{\arraystretch}{1.22}
\resizebox{\textwidth}{!}{%
\begin{tabular}{ll rrrr c l}
\toprule
\textbf{ID} & \textbf{Scoring Parent} & \textbf{Total} & \textbf{Core (3)} & \textbf{Standard (2)} & \textbf{Auxiliary (1)} & \textbf{Dim.\ Wt.} & \textbf{Primary Verification Focus} \\
\midrule
C1 & Entity form \& appearance & 972 & 292 & 678 & 2 & $1/3$ of $C$ & Instance-level 3D shape, part geometry, proportions, materials \\
C2 & Spatial configuration & 460 & 77 & 379 & 4 & $1/3$ of $C$ & 3D coordinates, camera-relative layout, depth layering, alignment \\
C3 & Structural integrity \& support & 513 & 74 & 438 & 1 & $1/3$ of $C$ & Flush contacts, resting support, attachment joints, non-floating assembly \\
\midrule
T1 & Task completion \& consistency & 926 & 778 & 103 & 45 & $0.1$ of $T$ & Goal endpoints, deliverables, object identity \& inventory, $\tau$ handoff \\
T2 & Motion \& behavior & 424 & 181 & 243 & 0 & $0.3$ of $T$ & Kinematic smoothness, articulated trajectories, non-snapping motion \\
T3 & Physical interaction \& causality & 602 & 459 & 143 & 0 & $0.3$ of $T$ & Contact-mediated force transfer, collision clearance, causal chains \\
T4 & Dependent dynamics \& state change & 336 & 36 & 299 & 1 & $0.3$ of $T$ & Persistent state updates, deformation/fluid conservation, post-$\tau$ continuity \\
\midrule
\multicolumn{2}{l}{\textbf{All parents (158 tasks)}} & \textbf{4,233} & \textbf{1,897} & \textbf{2,283} & \textbf{53} & $0.5\,C + 0.5\,T$ & Hybrid programmatic Blender scene checks + multi-view VLM judging \\
\bottomrule
\end{tabular}%
}
\endgroup
\end{table}

\paragraph{Graded credits, conditional gating, and evidence rules.}
Each atomic check receives one of four graded credits: \texttt{met} ($1.0$: concrete positive evidence satisfies the check at instance level), \texttt{minor\_defect} ($0.5$: core 3D property or event holds with localized geometric, timing, or visual blemishes), \texttt{major\_defect} ($0.25$: partial attempt with severe distortion, interpenetration, floating support, or broken coupling), and \texttt{not\_met} ($0.0$: omitted, contradicted, or invalid). Where a task registers programmatic Blender Python checks on \texttt{scene.blend}, their valid binary verdicts take precedence; all visual and behavioral checks are graded by the fixed VLM judge (\texttt{GPT-6.2-sol}, \texttt{medium} effort, \texttt{Codex} 0.163.0) from off-axis diagnostic 3D renders, coarse timeline strips, and dense frame windows around $t = \tau$ and key contact events. If a submission omits a prerequisite event such that every conditional downstream check under a dependent transition parent goes untriggered, that parent scores $0$.

\section{Extended Quantitative Breakdowns and Resource Accounting}
\label{app:breakdown}

\paragraph{Visual styles and primary subject classes.}
Table~\ref{tab:style_subject} complements Figures~\ref{fig:domain_radar} and~\ref{fig:task_tracks} with fine-grained scores stratified by input visual style and primary subject class across all eight systems. Two consistent cross-system patterns emerge. First, clean computer-generated styles (\emph{Diagrams}, \emph{Simulation}, and \emph{Stylized render}) yield the highest eight-system means (62.2--68.3), ahead of \emph{Real captures}, \emph{Animations}, and \emph{Paintings} (53.8--58.1), where cluttered lighting, camera distortion, or stylized non-perspective projections hinder single-view 3D depth recovery. Second, across primary subject classes, articulated organic subjects are hardest: \emph{Humans} and \emph{Animals} are the two lowest-scoring categories on average (53.6 and 53.9) and rank among the three lowest categories for every evaluated system, including 79.29 and 82.78 on \texttt{GPT-6.2-Astra}, whereas \emph{Robots}, \emph{Environments}, and \emph{Machines} score highest (61.3--63.2).

\begin{table}[ht]
\centering
\caption{Mean score stratified by input visual style (top) and primary subject class (bottom) across all eight evaluated systems. Task counts are shown in parentheses. Best per row is in \textbf{bold}, second best is \underline{underlined}. All rows use the full 158-task denominator. \textsuperscript{\dag}Open-weight model.}
\label{tab:style_subject}
\small
\begingroup
\setlength{\tabcolsep}{4.2pt}
\renewcommand{\arraystretch}{1.40}
\resizebox{\textwidth}{!}{%
\begin{tabular}{l cccccccc c}
\toprule
\textbf{Category (Tasks)} & \textbf{GPT-6.2-Astra} & \textbf{GPT-6.2-sol} & \textbf{Kimi K3.1}\textsuperscript{\dag} & \textbf{GLM-5.4} & \textbf{Qwen4-Max} & \textbf{Doubao-Seed} & \textbf{Qwen4-35B}\textsuperscript{\dag} & \textbf{DeepSeek V4.1}\textsuperscript{\dag} & \textbf{Mean} \\
\midrule
\multicolumn{10}{l}{\textit{By input visual style}} \\
Stylized render (50) & \cellcolor{heatblue!27}\textbf{90.94} & \cellcolor{heatblue!26}\underline{88.30} & \cellcolor{heatblue!15}67.61 & \cellcolor{heatblue!8}54.82 & \cellcolor{heatblue!8}54.51 & \cellcolor{heatblue!5}48.35 & \cellcolor{heatblue!5}48.83 & \cellcolor{heatblue!3}44.33 & 62.21 \\
Real capture (46) & \cellcolor{heatblue!27}\textbf{87.45} & \cellcolor{heatblue!25}\underline{83.29} & \cellcolor{heatblue!11}58.87 & \cellcolor{heatblue!7}51.08 & \cellcolor{heatblue!7}51.18 & \cellcolor{heatblue!3}44.69 & \cellcolor{heatblue!3}44.14 & \cellcolor{heatblue!3}44.00 & 58.09 \\
Animation (34) & \cellcolor{heatblue!27}\textbf{84.96} & \cellcolor{heatblue!24}\underline{79.30} & \cellcolor{heatblue!11}56.08 & \cellcolor{heatblue!9}51.41 & \cellcolor{heatblue!6}46.76 & \cellcolor{heatblue!5}45.46 & \cellcolor{heatblue!4}43.30 & \cellcolor{heatblue!3}41.28 & 56.07 \\
Simulation (17) & \cellcolor{heatblue!27}\textbf{90.25} & \cellcolor{heatblue!25}\underline{87.60} & \cellcolor{heatblue!13}66.71 & \cellcolor{heatblue!7}56.50 & \cellcolor{heatblue!9}59.49 & \cellcolor{heatblue!3}50.34 & \cellcolor{heatblue!5}52.18 & \cellcolor{heatblue!3}49.64 & 64.09 \\
Diagram (5) & \cellcolor{heatblue!27}\textbf{92.46} & \cellcolor{heatblue!25}\underline{88.33} & \cellcolor{heatblue!15}71.93 & \cellcolor{heatblue!14}68.61 & \cellcolor{heatblue!3}49.93 & \cellcolor{heatblue!12}65.86 & \cellcolor{heatblue!7}56.40 & \cellcolor{heatblue!5}53.15 & 68.33 \\
Painting (5) & \cellcolor{heatblue!27}\textbf{80.03} & \cellcolor{heatblue!26}\underline{78.34} & \cellcolor{heatblue!11}53.92 & \cellcolor{heatblue!8}49.35 & \cellcolor{heatblue!5}43.36 & \cellcolor{heatblue!3}40.61 & \cellcolor{heatblue!4}41.45 & \cellcolor{heatblue!4}43.05 & 53.76 \\
Pixel art (1) & \cellcolor{heatblue!26}\underline{95.85} & \cellcolor{heatblue!27}\textbf{98.48} & \cellcolor{heatblue!19}78.55 & \cellcolor{heatblue!12}63.57 & \cellcolor{heatblue!14}68.12 & \cellcolor{heatblue!3}40.81 & \cellcolor{heatblue!6}48.04 & \cellcolor{heatblue!9}55.18 & 68.58 \\
\midrule
\multicolumn{10}{l}{\textit{By primary subject class}} \\
Environment (65) & \cellcolor{heatblue!27}\textbf{89.85} & \cellcolor{heatblue!25}\underline{86.33} & \cellcolor{heatblue!13}64.98 & \cellcolor{heatblue!8}54.78 & \cellcolor{heatblue!9}56.45 & \cellcolor{heatblue!5}50.42 & \cellcolor{heatblue!5}49.60 & \cellcolor{heatblue!3}46.04 & 62.31 \\
Machine (28) & \cellcolor{heatblue!27}\textbf{90.91} & \cellcolor{heatblue!25}\underline{87.64} & \cellcolor{heatblue!11}62.65 & \cellcolor{heatblue!7}54.77 & \cellcolor{heatblue!5}50.52 & \cellcolor{heatblue!4}49.39 & \cellcolor{heatblue!3}47.19 & \cellcolor{heatblue!3}47.52 & 61.32 \\
Animal (24) & \cellcolor{heatblue!27}\textbf{82.78} & \cellcolor{heatblue!24}\underline{78.17} & \cellcolor{heatblue!10}52.65 & \cellcolor{heatblue!6}46.97 & \cellcolor{heatblue!5}44.51 & \cellcolor{heatblue!4}43.32 & \cellcolor{heatblue!3}40.94 & \cellcolor{heatblue!4}41.92 & 53.91 \\
Robot (17) & \cellcolor{heatblue!27}\textbf{90.95} & \cellcolor{heatblue!26}\underline{88.89} & \cellcolor{heatblue!16}69.68 & \cellcolor{heatblue!10}60.07 & \cellcolor{heatblue!7}53.24 & \cellcolor{heatblue!3}46.31 & \cellcolor{heatblue!4}48.47 & \cellcolor{heatblue!4}47.57 & 63.15 \\
Human (15) & \cellcolor{heatblue!27}\textbf{79.29} & \cellcolor{heatblue!25}\underline{76.04} & \cellcolor{heatblue!11}53.53 & \cellcolor{heatblue!10}50.83 & \cellcolor{heatblue!7}47.00 & \cellcolor{heatblue!4}42.13 & \cellcolor{heatblue!3}39.68 & \cellcolor{heatblue!3}40.39 & 53.61 \\
Vehicle (9) & \cellcolor{heatblue!27}\textbf{93.64} & \cellcolor{heatblue!24}\underline{85.63} & \cellcolor{heatblue!17}67.62 & \cellcolor{heatblue!10}49.67 & \cellcolor{heatblue!10}50.36 & \cellcolor{heatblue!5}36.50 & \cellcolor{heatblue!9}46.86 & \cellcolor{heatblue!3}31.14 & 57.68 \\
\bottomrule
\end{tabular}%
}
\endgroup
\end{table}

\FloatBarrier
\paragraph{Resource consumption and cost accounting.}
Table~\ref{tab:resource_accounting} reports the per-task token volume, prompt-cache hit rates, container wall-clock durations, and estimated API costs underlying Figure~\ref{fig:pareto}. On managed API endpoints, prompt caching absorbs 87.4\% to 98.6\% of input tokens, keeping mean inference costs between \$2.87 and \$18.67 per task despite 8M to 79M total tokens per rollout; the self-hosted \texttt{Qwen4-35B-A3B} endpoint is priced at public list rates without cache discounts (\$1.38). Cost figures apply public vendor list prices to uncached input, cached input, and generated output tokens, excluding unreported cache-write surcharges and container compute.

\begin{table}[!ht]
\centering
\caption{Per-task resource consumption and estimated inference cost across all eight evaluated systems. Scores use the full 158-task denominator; resource columns average over rollouts with recorded usage and timing. \textsuperscript{\dag}Open-weight model. \textsuperscript{*}Self-hosted SGLang endpoint does not report prompt-cache splits; estimated cost uses public list pricing without cache discounts.}
\label{tab:resource_accounting}
\small
\begingroup
\setlength{\tabcolsep}{4.4pt}
\renewcommand{\arraystretch}{1.38}
\resizebox{\textwidth}{!}{%
\begin{tabular}{l c rrr rr c}
\toprule
 & \textbf{Score} & \textbf{Cache Hit} & \textbf{Output} & \textbf{Total Tok.} & \multicolumn{2}{c}{\textbf{Duration (min)}} & \textbf{Est.\ Cost} \\
\cmidrule(lr){6-7}
\textbf{System} & \textbf{(Mean)} & \textbf{(\%)} & \textbf{(k)} & \textbf{(M)} & \textbf{Med.\ [IQR]} & \textbf{Mean} & \textbf{(USD)} \\
\midrule
\modellogo{openai}GPT-6.2-Astra & \textbf{88.30} & 87.4 & 107.5 & \underline{10.79} & \textbf{85.0} [66.8, 127.2] & \underline{99.5} & \$18.67 \\
\modellogo{openai}GPT-6.2-sol & \underline{84.58} & 88.6 & \textbf{96.2} & \textbf{7.97} & \underline{85.4} [70.6, 112.7] & \textbf{92.6} & \$3.47 \\
\modellogo{kimi-color}Kimi K3.1 Pro\textsuperscript{\dag} & 62.26 & 91.2 & 113.1 & 20.53 & 137.7 [112.3, 173.3] & 149.8 & \$8.42 \\
\modellogo{glm}GLM-5.4 & 53.50 & \textbf{98.6} & \underline{104.8} & 14.14 & 145.8 [103.5, 190.9] & 151.7 & \$4.34 \\
\modellogo{qwen-color}Qwen4-Max & 52.00 & 93.7 & 130.2 & 16.47 & 89.6 [71.5, 132.7] & 108.2 & \$6.01 \\
\modellogo{doubao-color}Doubao-Seed-Evolving & 47.14 & \underline{93.9} & 190.8 & 19.92 & 137.5 [109.2, 169.9] & 141.8 & \$5.26 \\
\modellogo{qwen-color}Qwen4-35B-A3B\textsuperscript{\dag*} & 46.64 & \emptycell & 168.5 & 22.18 & 117.2 [86.2, 175.0] & 136.1 & \textbf{\$1.38} \\
\modellogo{deepseek-color}DeepSeek V4.1 Flash\textsuperscript{\dag} & 44.46 & 93.3 & 761.6 & 78.70 & 206.9 [181.9, 225.1] & 209.6 & \underline{\$2.87} \\
\bottomrule
\end{tabular}%
}
\endgroup
\end{table}

\FloatBarrier
\clearpage
\section{Evaluation Environment and System Configurations}
\label{app:setup}

Table~\ref{tab:env_config} documents the pinned container environment and evaluated model--harness configurations for reproducibility. Both rollout and grading containers share the same base OS and headless Blender 4.0.2 runtime, but execute in strictly separate images so the agent never accesses rubric data, verifier scripts, or judge credentials.

\begin{table}[!ht]
\centering
\caption{Reproducibility summary for the Harbor container runtime (top) and evaluated model--harness systems (bottom). All systems run at their highest supported reasoning effort without human intervention.}
\label{tab:env_config}
\small
\begingroup
\setlength{\tabcolsep}{5.2pt}
\renewcommand{\arraystretch}{1.20}
\resizebox{\textwidth}{!}{%
\begin{tabular}{ll l}
\toprule
\multicolumn{3}{l}{\textbf{(a) Container and Verification Runtime Specification}} \\
\midrule
\textbf{Component} & \textbf{Setting} & \textbf{Pinned Details} \\
\midrule
Base image \& 3D engine & Ubuntu 24.04 + Blender 4.0.2 & Headless Blender 4.0.2, Node.js 22.21.1, \texttt{ffmpeg}, EGL/OpenGL libs \\
Python scientific stack & Virtualenv \texttt{/opt/cwm} & \texttt{numpy 1.26.4}, \texttt{scipy 1.15.2}, \texttt{pillow 11.1.0}, \texttt{shapely 2.0.7}, \texttt{pybullet 3.2.7} \\
Agent rollout container & 8 vCPUs, 24\,GiB RAM, 20\,GiB disk & 0 GPUs, \texttt{no-network} isolation, 4\,h (14,400\,s) wall-clock budget \\
Sealed grading container & 4 vCPUs, 24\,GiB RAM (separate image) & 1\,h (3,600\,s) grading limit, build-time SHA-256 manifest verification \\
Fixed visual judge & \texttt{GPT-6.2-sol} (\texttt{medium} effort) & Isolated \texttt{Codex} 0.163.0 binary; single grading pass per rollout \\
\bottomrule
\end{tabular}%
}

\vspace{6pt}

\resizebox{\textwidth}{!}{%
\begin{tabular}{lllll}
\toprule
\multicolumn{5}{l}{\textbf{(b) Evaluated Model--Harness Roster}} \\
\midrule
\textbf{System} & \textbf{Weights} & \textbf{Harness} & \textbf{Effort} & \textbf{Inference Access Mode} \\
\midrule
\modellogo{openai}GPT-6.2-Astra & Proprietary & Codex & \texttt{max} & Managed API gateway \\
\modellogo{openai}GPT-6.2-sol & Proprietary & Codex & \texttt{max} & Managed API gateway \\
\modellogo{kimi-color}Kimi K3.1 Pro\textsuperscript{\dag} & Open-weight & Claude Code & \texttt{max} & Managed API gateway \\
\modellogo{glm}GLM-5.4 & Proprietary & Claude Code & \texttt{max} & Managed API gateway \\
\modellogo{qwen-color}Qwen4-Max & Proprietary & Claude Code & \texttt{xhigh} & Managed API gateway \\
\modellogo{doubao-color}Doubao-Seed-Evolving & Proprietary & Claude Code & \texttt{max} & Managed API gateway \\
\modellogo{qwen-color}Qwen4-35B-A3B\textsuperscript{\dag} & Open-weight & Claude Code & \texttt{xhigh} & Self-hosted SGLang (256K ctx) \\
\modellogo{deepseek-color}DeepSeek V4.1 Flash\textsuperscript{\dag} & Open-weight & Claude Code & \texttt{max} & Managed API gateway \\
\bottomrule
\end{tabular}%
}
\endgroup
\end{table}

\end{document}